\documentclass[letterpaper]{article} % DO NOT CHANGE THIS
\usepackage{aaai2027}  % DO NOT CHANGE THIS
\usepackage[hyphens]{url}  % DO NOT CHANGE THIS
\usepackage{graphicx} % DO NOT CHANGE THIS
\usepackage{multirow}
\usepackage{subcaption}
\usepackage{natbib}  % DO NOT CHANGE THIS AND DO NOT ADD ANY OPTIONS TO IT
\usepackage{caption} % DO NOT CHANGE THIS AND DO NOT ADD ANY OPTIONS TO IT
\usepackage{algorithm}
\usepackage{algorithmic}
\usepackage{amsmath} 
\usepackage{amsfonts}

\usepackage{newfloat}
\usepackage{listings}
\DeclareCaptionStyle{ruled}{labelfont=normalfont,labelsep=colon,strut=off} % DO NOT CHANGE THIS
\floatstyle{ruled}
\newfloat{listing}{tb}{lst}{}
\floatname{listing}{Listing}

\usepackage{booktabs}

\title{AAAI Press Formatting Instructions \\for Authors Using \LaTeX{} --- A Guide}
\author{
    Written by AAAI Press Staff\textsuperscript{\rm 1}\thanks{With help from the AAAI Publications Committee.}\\
    AAAI Style Contributions by Peter Patel Schneider,
    Sunil Issar,\\
    J. Scott Penberthy,
    George Ferguson,
    Hans Guesgen,
    Min Chen\equalcontrib\corresponding,
    Marc Pujol-Gonzalez\equalcontrib\corresponding
}
\affiliations{
    \textsuperscript{\rm 1}Association for the Advancement of Artificial Intelligence\\
    1101 Pennsylvania Ave, NW Suite 300\\
    Washington, DC 20004 USA\\
    proceedings-questions@aaai.org
}

\title{RegGraft: Region-Aware Block Reuse in Diffusion Transformers}
\author {
    Donghao Song\textsuperscript{\rm 1,2},
    Dongxiao Hu\textsuperscript{\rm 1},
    Yaoxu Wang\textsuperscript{\rm 3,4},
    Jia Wang\textsuperscript{\rm 1},
    Min Chen\textsuperscript{\rm 1}\corresponding,
    Zhibo Pang\textsuperscript{\rm 5}\corresponding
}
\affiliations {
    \textsuperscript{\rm 1}Academy of Artificial Intelligence and Advanced Technology, Xi'an Jiaotong-Liverpool University, Suzhou, China\\
    \textsuperscript{\rm 2}School of Computer Science and Informatics, University of Liverpool, Liverpool, United Kingdom\\ 
    \textsuperscript{\rm 3}Shenyang Institute of Automation, Chinese Academy of Sciences, Shenyang, China\\
    \textsuperscript{\rm 4}University of Chinese Academy of Sciences, Beijing, China\\
    \textsuperscript{\rm 5}School of Advanced Manufacturing and Robotics, Peking University, Beijing, China\\
    \{Donghao.Song21, Dongxiao.Hu22\}@student.xjtlu.edu.cn, wangyaoxu24@mails.ucas.ac.cn, \{Jia.Wang02, Min.Chen\}@xjtlu.edu.cn, zhibo.pang@pku.edu.cn
}

\begin{document}

\maketitle

\begin{abstract}

Diffusion Transformers have become a core architecture for high-quality generative modeling, but training them from scratch remains computationally expensive. Prior representation analyses and our Centered Kernel Alignment (CKA) measurements show that pretrained Diffusion Transformers develop contiguous depth-wise regions with high within-region similarity. Motivated by this observation, we study whether pretrained blocks from these regions can be reused as parameter-level initialization units for a target generative model. We introduce RegGraft, a region-aware block reuse method that supports two transfer settings. When donor and target blocks have compatible parameter shapes, RegGraft directly copies the selected pretrained blocks and provides early-optimization gains on the target task. When their attention-head counts or dimensions differ, RegGraft applies deterministic tensor-subspace mapping, while unmatched parameter entries retain the target-native initialization. After grafting, all parameters are optimized end-to-end with the original generative objective, without auxiliary representation losses, frozen teachers, or inference-time modules. Experiments on image, robot action, and audio generation demonstrate that block-level parameter reuse can accelerate early training and that cross-model grafting with heuristic parameter mapping can retain useful initialization information.

\end{abstract}

\section{Introduction}

\begin{figure}[t]
\centering
\includegraphics[width=\linewidth]{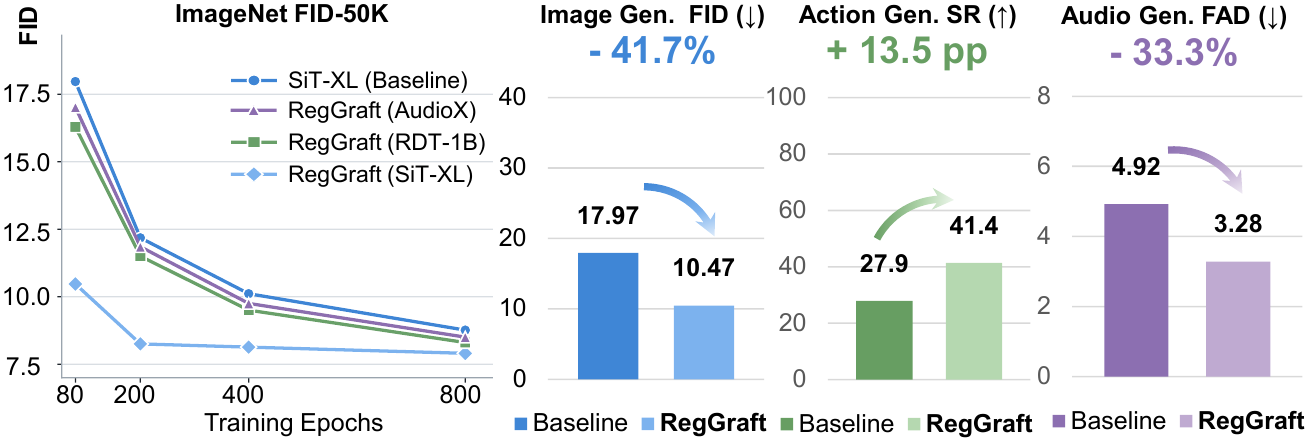}
\caption{
\textbf{Early target-stage improvements across domains.} All RegGraft results reuse the donor's CKA-middle region. On ImageNet, Shape-Compatible SiT reuse yields the largest FID gain, while cross-domain Heterogeneous RDT-1B and AudioX donors provide smaller improvements. The robot-action and audio headline results use Shape-Compatible RDT-1B and AudioX donors, respectively. All results assume that a pretrained donor is available; target-stage epochs exclude donor pretraining.
}
\label{fig:pri}
\end{figure}

Diffusion models are driving state-of-the-art generative performance across diverse domains, including image~\cite{Rombach_2022_CVPR,pmlr-v235-esser24a}, video~\cite{hacohen2024ltx,yang2025cogvideox}, audio~\cite{ijcai2022p577,3664647,tian2026audiox}, and robot-action generation~\cite{li2024cogact,10900471,BlackK-RSS-25}. The core of these breakthroughs heavily relies on Diffusion Transformers (DiTs), whose repeated-block architectures demand formidable computational resources to train from scratch. While standard practice mitigates this cost by fine-tuning complete pretrained checkpoints, full-model reuse becomes unviable when target models operate under strict parameter budgets, altered network depths, or mismatched task-specific interfaces. Although prior model-growth techniques attempt to adapt Transformers through progressive module replacement~\cite{xu-etal-2020-bert,pmlr-v162-shen22f}, they lack a principled criterion for subset selection. Since feature transferability varies drastically with network depth~\cite{yosinski2014transferable}, these physical and architectural constraints raise a fundamental question: \textit{When only a limited subset of blocks can be retained, which contiguous depth-wise region of a pretrained donor provides the most effective initialization prior for a target model?} Figure~\ref{fig:pri} previews the early target-stage gains unlocked by addressing this question across three domains.

\begin{figure*}[t]
\centering
\includegraphics[width=\textwidth]{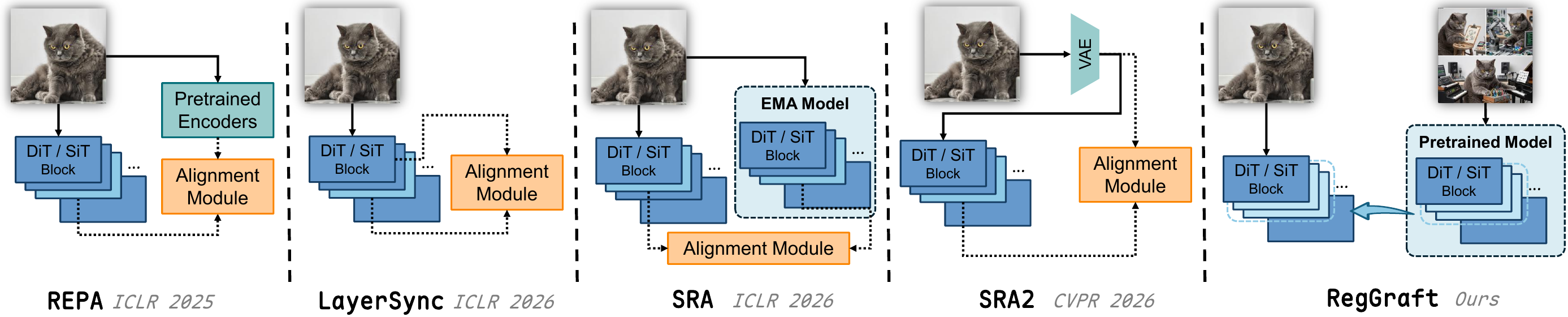}
\caption{
\textbf{Comparison between active representation alignment and region-aware block reuse.}
Existing methods continuously constrain internal representations during training using external encoders, internal blocks, EMA models, or auxiliary encoders. In contrast, RegGraft transfers selected pretrained block parameters only at initialization. The assembled target model is subsequently optimized end-to-end using the original generative objective, without auxiliary representation losses or inference-time modules.
}
\label{fig:comparison}
\end{figure*}

To answer this, we investigate the internal representation dynamics of pretrained DiTs. Layer-wise similarity analyses using Centered Kernel Alignment (CKA)~\cite{kornblith2019similarity} reveal that deep vision and diffusion backbones inherently develop depth-dependent functional clusters~\cite{raghu2021do,NEURIPS2025_83fe5a77}. Specifically, our CKA measurements show that pretrained DiTs consistently exhibit a broad, highly redundant middle region. The choice of extracting a \textit{contiguous} region rather than isolated blocks is physically motivated by the DiT architecture~\cite{Peebles_2023_ICCV,10.1007/978-3-031-72980-5_2}: residual, normalization, and conditioning pathways tightly couple neighboring layers. Thus, a contiguous block sequence inherently retains more coherent donor context under a fixed parameter budget.

Crucially, how should we harness this structural prior? As contrasted in Figure~\ref{fig:comparison}, recent representation-guidance paradigms (e.g., REPA, LayerSync) constantly constrain internal representations during training via external encoders, EMA models, or auxiliary losses~\cite{yu2025representation,haghighi2026layersync}. In stark contrast, we propose treating the transferred blocks strictly as one-time, parameter-level initialization units. This ``initialization-only'' strategy requires no active alignment overhead, frozen teachers, or inference-time modules, allowing the assembled target model to be optimized end-to-end solely with its native generative objective. 

To actualize this zero-overhead paradigm, we introduce \textbf{RegGraft}, a region-aware block reuse framework that explicitly decouples CKA-based region selection from parameter shape compatibility. RegGraft assumes that donor and target have comparable block depths: their block counts must not differ so substantially that an equal-length, order-preserving correspondence ceases to represent similar relative depths. Before target training begins, RegGraft utilizes donor-side CKA to identify the contiguous middle region. To subsequently transfer these selected blocks under varied target constraints, RegGraft operates in two distinct modes: (1) \textit{Shape-Compatible Reuse:} When donor and target blocks share identical layer dimensions, RegGraft directly copies the selected parameter dictionary, providing immediate early-optimization gains on in-domain target tasks. (2) \textit{Heterogeneous Reuse:} When extending to cross-domain donors (e.g., robot-action or audio) with mismatched attention-head counts or widths, RegGraft applies a deterministic coordinate-overlap subspace mapping. Matched parameter slices are transferred, while unmatched entries and task-specific interfaces remain target-native. Following this initialization step, the fully assembled target model is optimized end-to-end using its original generative objective, ensuring seamless adaptation. Ultimately, by decoupling structural region selection from tensor-level matching, RegGraft serves as a versatile, plug-and-play initialization strategy that elegantly bridges the gap between in-domain model scaling and cross-modal knowledge transfer. Our main contributions are summarized as follows:

\begin{itemize}
    \item We formulate the donor's CKA-identified middle region as a highly transferable DiT initialization unit, providing a matched-budget evaluation protocol to systematically compare depth-wise region transferability without auxiliary training costs.
    \item We demonstrate that CKA-middle parameter grafting significantly accelerates early-stage optimization. Under fixed-budget constraints, this broad middle region consistently outperforms early, late, or random structural alternatives.
    \item We extend region reuse to heterogeneous cross-domain pairs (image, audio, and robotics) via deterministic coordinate-overlap mapping. Supported by extensive gate and random-weight controls, we show that this heuristic mapping successfully retains useful pretrained initialization priors across disparate architectural boundaries.
\end{itemize}

\section{Related Work}

\subsection{Diffusion Transformers and Representation}

Recent image, video, audio, robot-action and language generation diffusion systems commonly use repeated Transformer blocks, motivating contiguous regions as reuse units~\cite{pmlr-v235-esser24a,10.1007/978-3-031-72980-5_2,hacohen2024ltx,yang2025cogvideox,wan2025wan,tian2026audiox,li2024cogact,10900471,bjorck2025gr00t,chen2026langflow,hu2026elf}. Representation-guidance methods such as REPA, LayerSync, SRA, and SRA2 impose external, internal, or EMA-based constraints during optimization~\cite{yu2025representation,haghighi2026layersync,jiang2026representation,Wang_2026_CVPR}; RegGraft instead transfers parameters once and retains the original target objective.

\subsection{Parameter Reuse and Model Composition}

Model-growth methods expand pretrained networks through function-preserving or learned mappings, block insertion, or depth up-scaling~\cite{chen2016net2net,wang2023ligo,pan2023mango,wu2024llamapro,kim2024solar}. Weight selection copies parameter subsets~\cite{ICLR2024_3dae45d2}, model stitching learns interfaces between pretrained segments~\cite{NEURIPS2021_01ded425,pan2023stitchable}, and recent model-merging methods align hidden units or correlated features before combining models~\cite{ainsworth2023git,stoica2024zipit}. RegGraft instead evaluates the depth-wise value of contiguous blocks while retaining target-native interfaces and unmatched parameters; Heterogeneous reuse is a low-cost copying heuristic rather than a parameter-alignment theory.

\section{Methodology}

\subsection{Preliminaries}

We represent a donor and a target Diffusion Transformer as
\begin{equation}
 \mathcal{M}^{q}
 =
 \left(
 S^{q},
 \{\mathcal{B}^{q}_{i}\}_{i=1}^{L_q},
 H^{q}
 \right),
 \qquad q\in\{s,t\},
\end{equation}
where $s$ and $t$ index donor and target, and $S^{q}$, $\mathcal{B}^{q}_{i}$, $L_q$, and $H^{q}$ denote the input interface, Transformer blocks, block count, and task-specific head. RegGraft modifies only target blocks paired with the donor's CKA-middle region; the target interface, head, unselected blocks, and unmatched entries remain native.

\subsection{CKA Analysis of Depth-Wise Regions}

\begin{figure}[htp]
    \centering
    \begin{subfigure}[b]{0.22\textwidth}
        \centering
        \includegraphics[width=\textwidth]{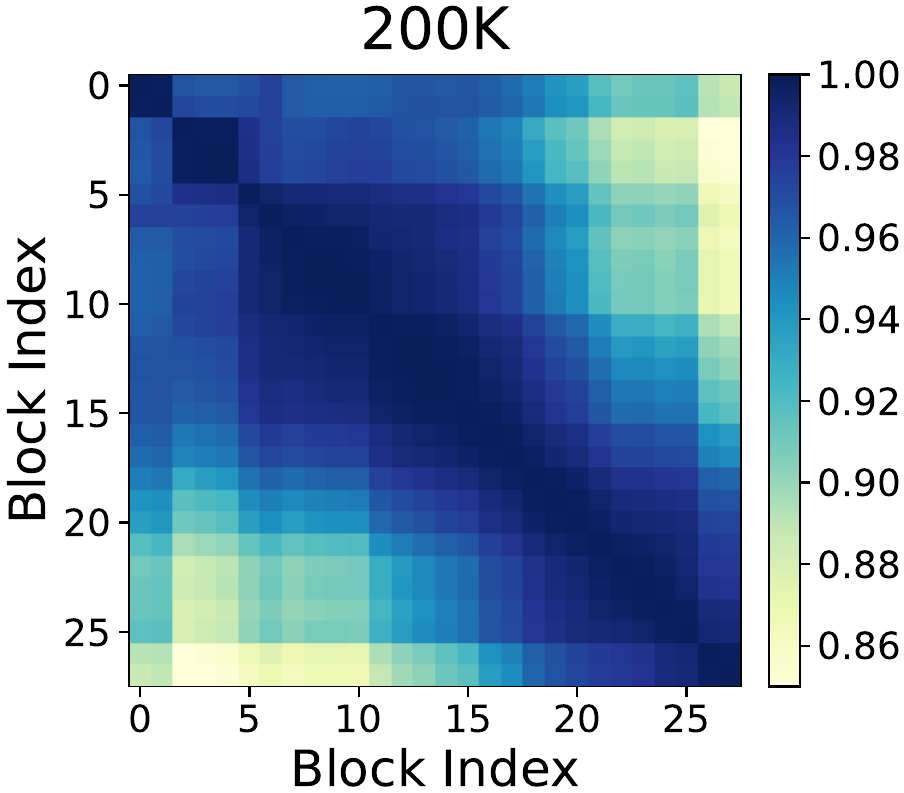}
    \end{subfigure}\hfill
    \begin{subfigure}[b]{0.22\textwidth}
        \centering
        \includegraphics[width=\textwidth]{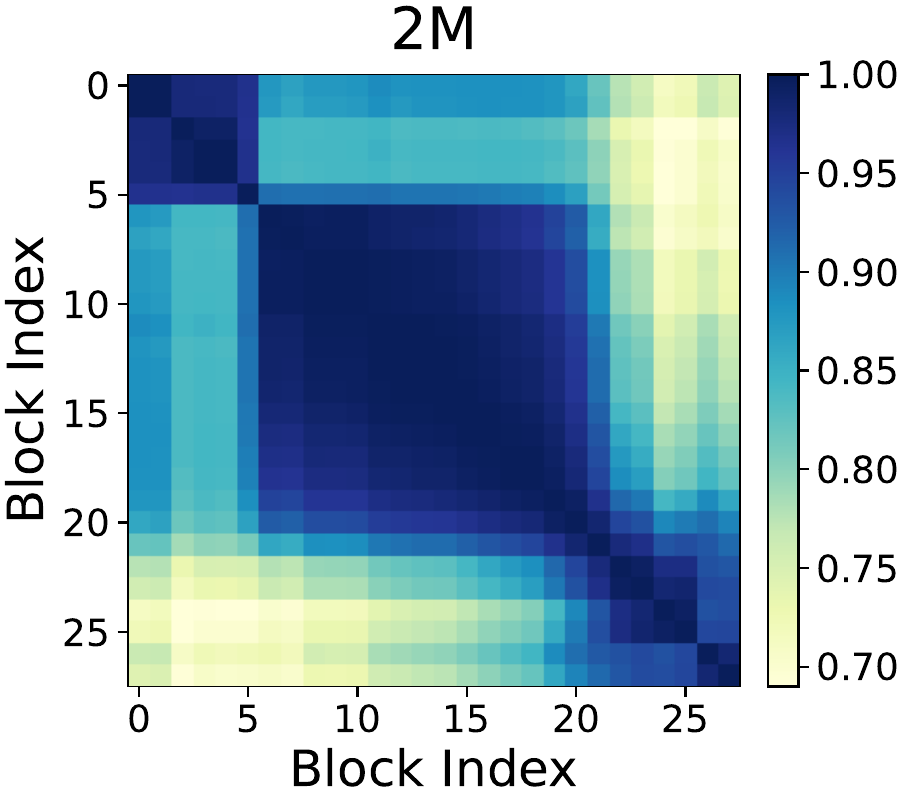}
    \end{subfigure}\hfill
    \caption{
    \textbf{Evolution of block-output similarity.} CKA matrices at 200K and 2M training iterations show increasingly pronounced contiguous regions. The converged matrix provides a coarse candidate partition; repeated estimates preserve the early/intermediate/late structure but may shift individual boundaries by one or two blocks.
    }
    \label{fig:coverage_plots}
\end{figure}

For each donor, we collect block outputs from one batch of $N=128$ fixed native-domain inputs. For block $i$, $\mathbf{U}^{s}_{i}\in\mathbb{R}^{N\times T_s\times d_i}$, where $T_s$ excludes conditioning tokens and $d_i$ is block width. Native conditions are class labels for images, observation--language conditions for robot actions, and text for audio. CKA is computed within each donor, never across modalities.

Each CKA estimate shares sampled inputs, diffusion timesteps, noise, and conditions across block pairs. Outputs are reshaped into $\mathbf{Z}^{s}_{i}\in\mathbb{R}^{NT_s\times d_i}$ and linearly subsampled to at most 512 token observations before pairwise linear CKA without token-average pooling. For centered $X=\mathbf{Z}^{s}_{i}$ and $Y=\mathbf{Z}^{s}_{j}$ sharing the observation axis,
\begin{equation}
\operatorname{CKA}(X,Y)=
\frac{\lVert X^{\mathsf T}Y\rVert_F^2}
{\lVert X^{\mathsf T}X\rVert_F\,\lVert Y^{\mathsf T}Y\rVert_F}.
\end{equation}
Figure~\ref{fig:coverage_plots} illustrates the emergence of coarse depth-wise regions during donor training.

Before target training or result inspection, pronounced transitions between contiguous high-similarity areas in the converged donor CKA matrix define candidate boundaries. For SiT-XL/2, they yield blocks 1--6, 7--22, and 23--28. Repeated estimates preserve this pattern but may shift boundaries by one or two blocks. As segmentation is visual, these fixed ranges are candidate proposals, not precise optima.

SiT-XL/2's CKA-derived 7--22 region coincides with its geometric middle 16-block window. For RDT-1B and AudioX, CKA instead gives 10--23 and 5--15 versus geometric windows 8--21 and 7--17. Thus SiT tests a broad middle-region prior, while non-image donors test noncentral CKA proposals. CKA is a donor-side diagnostic and candidate-region prior, not an exact boundary optimizer.

Stability tests vary input count, independent batches, timesteps, noise, and token subsampling without target FID. The reference range is modal throughout, with exact endpoint agreement of at least 60\% at the smallest settings and 80\% otherwise.

\begin{figure*}[ht]
\centering
\includegraphics[width=\linewidth]{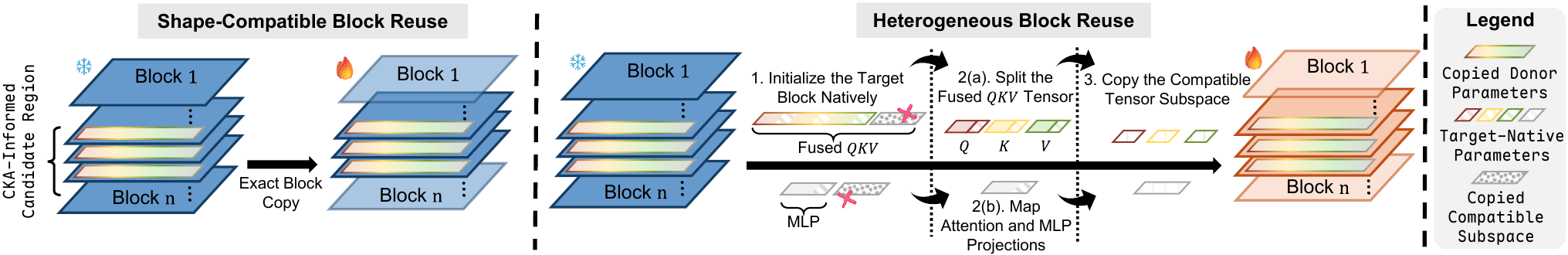}
\caption{
\textbf{RegGraft separates CKA-middle selection from parameter transfer.}
CKA identifies the middle region in the pretrained donor, independently of the donor--target domain relation. Shape-Compatible block pairs use exact copying, whereas Heterogeneous pairs copy coordinate-aligned $QKV$, attention-output, and MLP tensor overlaps while unmatched entries and target-specific interfaces remain native. The assembled target is subsequently optimized end-to-end with its original objective.
}
\label{fig:reggraft_arch}
\end{figure*}

\subsection{Block Correspondence and Parameter Grafting}

Let $\mathcal{I}^{s}_{\mathrm{CKA\text{-}mid}}=[a_s,b_s]\subseteq\{1,\ldots,L_s\}$ denote a contiguous donor region of length $K$, and let $\mathcal{I}^{t}=[a_t,b_t]\subseteq\{1,\ldots,L_t\}$ be an equal-length contiguous target placement. Both reuse modes apply the same order-preserving block correspondence
\begin{equation}
\pi(a_t+r)=a_s+r,\qquad r=0,\ldots,K-1,
\end{equation}
equivalently $\pi(i)=i+\delta$, where $\delta=a_s-a_t$. Primary CKA-middle configurations use same-index placement, $\mathcal{I}^{t}=\mathcal{I}^{s}_{\mathrm{CKA\text{-}mid}}$, so $\delta=0$. Ablations fix $\mathcal{I}^{t}$ at that placement while changing $\mathcal{I}^{s}$ and thus $\delta$. Both intervals are fixed before target training. Parameter compatibility controls copying within paired blocks, not placement. For Shape-Compatible Reuse, $\mathcal{K}_i$ is the complete block parameter dictionary. For Heterogeneous Reuse, it contains $Q$, $K$, $V$, attention-output, and both feed-forward projection weights and available biases. Other block-local keys remain native except residual gates described below.

\subsubsection{Shape-Compatible Reuse}

When donor and target blocks have identical parameter keys and shapes, Shape-Compatible Reuse copies the complete selected block parameter dictionary. This setting isolates depth-region transfer from tensor-shape mismatch.

\subsubsection{Heterogeneous Reuse}
\label{sec:shape_mapping}

A Heterogeneous pair fixes $\mathcal{I}^{t}$ independently of tensor dimensions, then uses the correspondence above. RDT-1B blocks 10--23 map to SiT-XL/2 blocks 10--23, and AudioX blocks 5--15 map to blocks 5--15. Equal-budget donor-window ablations retain these target intervals. After native target initialization, for a mapped matrix pair
$\mathbf{W}^{s}\in\mathbb{R}^{d_o^s\times d_i^s}$ and
$\mathbf{W}^{t,0}\in\mathbb{R}^{d_o^t\times d_i^t}$, define
$m_o=\min(d_o^s,d_o^t)$ and $m_i=\min(d_i^s,d_i^t)$. RegGraft initializes
\begin{equation}
\begin{aligned}
 \mathbf{W}^{t}
 &\leftarrow \mathbf{W}^{t,0},\\
 \mathbf{W}^{t}_{1:m_o,\,1:m_i}
 &\leftarrow \mathbf{W}^{s}_{1:m_o,\,1:m_i}.
\end{aligned}
\end{equation}
Only the overlap is overwritten; unmatched target entries remain native. One-dimensional biases use the analogous output overlap.

Fused $QKV$ tensors are split before independently copying each overlap; attention-output and feed-forward projections follow the same rule. In adaLN, $\gamma$ initializes every attention and feed-forward residual-gate entry in grafted blocks. Heterogeneous experiments use $\gamma=0.1$; ungrafted gates remain native. Coordinate-overlap copying depends on hidden-dimension and head order and is not invariant to function-preserving permutations. All parameters are subsequently trained end-to-end with the original target objective.

\section{Experiments}

RegGraft assumes an available pretrained donor. Epoch counts exclude donor pretraining and measure target-stage adaptation, not total compute from scratch. Fixed budgets model partial donor availability or prescribed block retention, not universal compute optimality. Unless stated otherwise, ImageNet, audio, and simulation results average five runs; real-world robotics uses 20 trials per task. Each comparison fixes target architecture, optimizer, data pipeline, and training budget, varying only initialization.

\subsection{In-Domain Region Transferability}

\subsubsection{ImageNet Setup}

We follow the standard SiT configuration on ImageNet-1K at $256\times256$ resolution~\cite{deng2009imagenet}. Center-cropped images are encoded as $\mathbf{z}\in\mathbb{R}^{32\times32\times4}$ using the pretrained Stable Diffusion VAE~\cite{Rombach_2022_CVPR}.

Our primary metric is Fr\'echet Inception Distance (FID)~\cite{heusel2017gans}. Unless stated otherwise, evaluation uses 250-step ODE sampling without classifier-free guidance and 50K generated samples.

\begin{figure*}[htp]
    \centering
    \includegraphics[width=\textwidth]{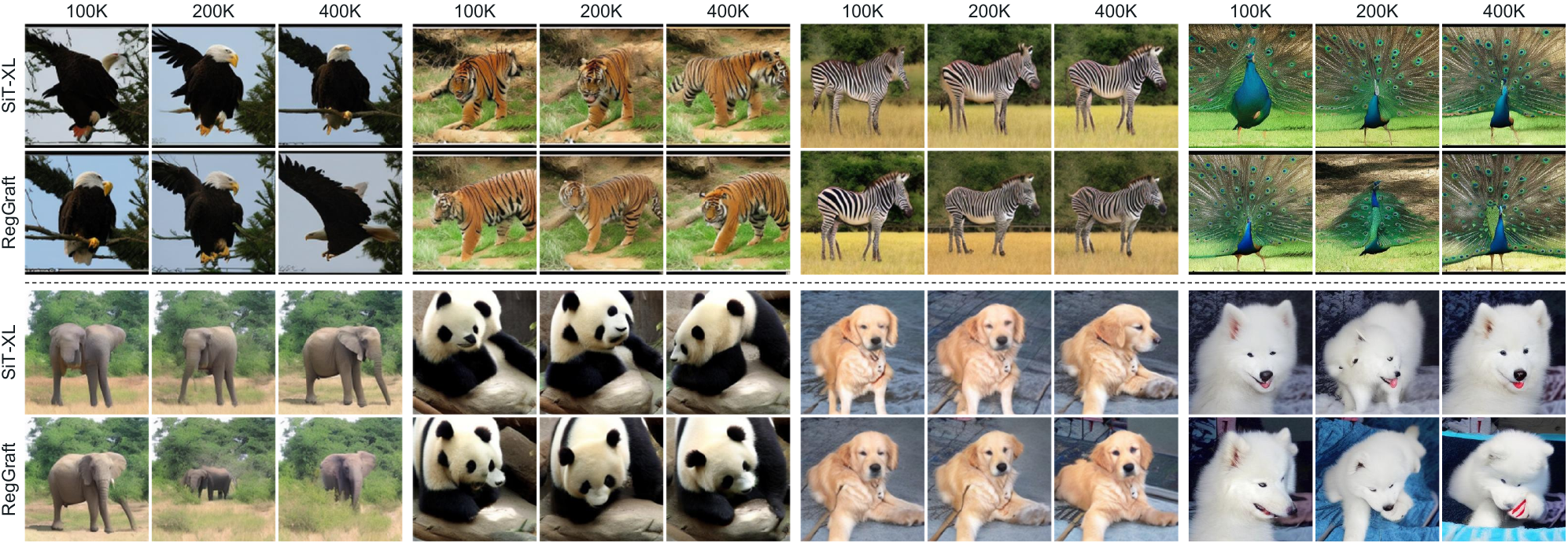} 
    \caption{
    \textbf{Qualitative comparison across training iterations.} We compare the target-from-scratch SiT-XL/2 baseline (top) with RegGraft using the SiT CKA middle region, blocks 7--22 (bottom), under the same CFG scale of 4.0. RegGraft produces more coherent object structures at the reported early training checkpoints.
}
    \label{fig:wide_image}
\end{figure*}

The fixed-budget study uses a SiT-XL donor pretrained on ImageNet for 400 epochs with the original objective. This same-task protocol measures which donor region best initializes a target with the other parameters reinitialized; it is not transfer to an unseen distribution. Scale comparisons use donors matching the target scale.

\subsubsection{Region Reuse under a Fixed Block Budget}

We fix the reuse budget to $K=16$ blocks in the 28-block SiT-XL/2 backbone and scan all 13 contiguous placements. Variants share the donor checkpoint, target modules, optimizer, budget, and paired seeds. Table~\ref{tab:sit_window_summary} reports the discriminating comparisons. RegGraft uses blocks 7--22; Early+middle (blocks 1--22) reuses six additional blocks and is a larger-budget ablation, not the advocated matched-budget configuration.

\begin{table}[hp]
\centering
\small
\begin{tabular}{@{}lccc@{}}
\toprule
Window & FID@80 & Rank & $\Delta$ \\
\midrule
CKA / geometric, 7--22 & $10.47$ & 1 & -- \\
Auto-CKA, 6--21 & $11.69$ & 3 & $-1.22$ \\
Early, 1--16 & $14.42$ & 11 & $-3.95$ \\
Late, 13--28 & $15.20$ & 13 & $-4.73$ \\
Best non-CKA window, 8--23 & $11.32$ & 2 & $-0.85$ \\
Random noncontiguous & $14.88$ & -- & -- \\
\bottomrule
\end{tabular}
\caption{\textbf{SiT-XL/2 fixed-budget window-scan summary.} All contiguous rows reuse $K=16$ blocks and are ranked among the 13 possible windows. FID values are means over five seeds; paired differences are CKA-minus-comparator FID over the same seeds.}
\label{tab:sit_window_summary}
\end{table}

Table~\ref{tab:sit_window_summary} separates placement from reuse quantity. The CKA/geometric window ranks first among 13 placements and improves mean FID by 0.85 over the best non-CKA window, with paired 95\% interval $[-0.88,-0.82]$. Its larger differences from early and late windows support a broad in-domain middle prior. The Auto-CKA heuristic, which marks a boundary when adjacent-block similarity exceeds a threshold, is suboptimal here (FID 11.69, rank 3), suggesting that ambiguous local boundaries are less reliable than the broad CKA-middle proposal. Since CKA and geometric middle coincide for SiT-XL/2, the RDT-1B and AudioX scans directly test CKA beyond geometric position.

\subsection{Early Target-Stage Optimization}

\begin{table}[h]
\centering
\small
\begin{tabular}{@{}lccc@{}}
\toprule
Method & Params & Epochs & FID$\downarrow$ \\
\midrule
SiT-B/2 & 130M & 80 & 36.19 \\
+ LayerSync & 130M & 80 & 30.00 \\
\textbf{+ RegGraft} (SiT-B) & 130M & 80 & \textbf{26.42} \\
\midrule
SiT-L/2 & 458M & 80 & 21.41 \\
+ LayerSync & 458M & 80 & 14.83 \\
\textbf{+ RegGraft} (SiT-L) & 458M & 80 & \textbf{12.76} \\
\midrule
SiT-XL/2 & 675M & 80 & 17.97 \\
+ LayerSync & 675M & 80 & 11.24 \\
\textbf{+ RegGraft} (SiT-XL) & 675M & 80 & \textbf{10.47} \\
\midrule
SiT-XL/2 & 675M & 200 & 12.18 \\
SiT-XL/2 & 675M & 400 & 10.11 \\
+ LayerSync & 675M & 200 & 8.28 \\
+ LayerSync & 675M & 400 & \textbf{6.94} \\
\textbf{+ RegGraft} (SiT-XL) & 675M & 200 & \textbf{8.25} \\
\textbf{+ RegGraft} (SiT-XL) & 675M & 400 & 8.13 \\
\bottomrule
\end{tabular}
\caption{\textbf{Target-stage FID comparison.} All rows use ImageNet ($256\times256$), batch size 256, and no CFG. Epochs exclude donor pretraining. RegGraft uses the donor's CKA middle region; for SiT-XL, this is blocks 7--22.}
\label{tab:acceleration_comparison}
\end{table}

Table~\ref{tab:acceleration_comparison} compares Shape-Compatible scale and target-stage budgets using the CKA middle (blocks 7--22 for SiT-XL). RegGraft improves early FID across three scales; its difference from LayerSync largely disappears by 200 epochs, and LayerSync is better at 400. Early+middle is not comparable because it reuses more blocks. Figure~\ref{fig:wide_image} shows matched qualitative examples; Heterogeneous comparisons appear in Section~\ref{sec:shape_mapping} and Table~\ref{tab:cross_domain_regions}.

\begin{table}[h]
\centering
\small
\begin{tabular}{@{}lcc@{}}
\toprule
Source region
& RDT-1B$\rightarrow$SiT
& AudioX$\rightarrow$SiT \\
\midrule
Native target
& 17.97
& 17.97 \\
Early
& 17.62 (1--14)
& 17.75 (1--11) \\
Geom. middle
& 16.91 (8--21)
& 17.45 (7--17) \\
\textbf{CKA middle}
& \textbf{16.29 (10--23)}
& \textbf{17.02 (5--15)} \\
Late
& 18.45 (15--28)
& 18.60 (14--24) \\
Random
& 17.65 (14 blocks)
& 17.72 (11 blocks) \\
\midrule
All mappable
& 18.15 (1--28)
& 18.30 (1--24) \\
\bottomrule
\end{tabular}
\caption{
\textbf{Cross-domain donor-region ablation.}
Each non-native entry reports mean FID and donor range. FID is measured after 80 target epochs. Equal-budget rows for each donor share block count, target indices, Heterogeneous mapping, gate, optimizer, and seeds; only the donor region changes. All-mappable reuse is a larger-budget reference. Across five runs, standard deviations are below 0.5 for non-random configurations; random-region runs vary more.
}
\label{tab:cross_domain_regions}
\end{table}

\subsection{Cross-Domain Region Transferability}

\subsubsection{Cross-Domain Donors for Image Generation}

We transfer regions from RDT-1B and AudioX, trained for robot action and audio generation, into the SiT-XL/2 image target. Their complete models cannot define ImageNet generators because their interfaces, conditions, objectives, and heads are task-specific. RegGraft retains the target image interface and head and applies Heterogeneous Reuse from Section~\ref{sec:shape_mapping}. Ranges and correspondences are fixed before training, without target FID. Both donors improve the native image target at the same target-stage budget. This tests middle-block initialization without transferring the donor interface; it does not imply that either complete donor performs the target task.

\begin{table*}[htp]
\centering
\small
\begin{tabular}{@{}lcccccccccc@{}}
\toprule
& & & \multicolumn{2}{c}{Range} & & \multicolumn{2}{c}{FID $\pm$ std} & \multicolumn{2}{c}{Rank} & \\
\cmidrule(lr){4-5}\cmidrule(lr){7-8}\cmidrule(lr){9-10}
Donor & $L_s$ & $K$ & CKA & Geom. & $\#W$ & CKA & Geom. & CKA & Geom. & $\Delta$ (95\% CI) \\
\midrule
RDT-1B & 28 & 14 & 10--23 & 8--21 & $15$ & $16.29 \pm 0.08$ & $16.91 \pm 0.10$ & 1 & 4 & $-0.62~[-0.66, -0.58]$ \\
AudioX & 24 & 11 & 5--15 & 7--17 & $14$ & $17.02 \pm 0.09$ & $17.45 \pm 0.12$ & 1 & 3 & $-0.43~[-0.46, -0.40]$ \\
\bottomrule
\end{tabular}
\caption{\textbf{Donor-specific CKA versus geometric-middle scan.} For each donor, all equal-length contiguous source windows of length $K$ are grafted into the same SiT-XL/2 target positions using the same Heterogeneous mapping, gate value, target-stage budget, and paired seeds. The CKA and geometric rows use the ranges reported in Table~\ref{tab:cross_domain_regions}; $\#\,\mathrm{windows}=L_s-K+1$. The table reports FID means and standard deviations, ascending ranks among all tested windows, and the mean paired CKA-minus-geometric FID with its two-sided 95\% Student-$t$ confidence interval over five paired seeds.}
\label{tab:window_scan}
\end{table*}

\subsubsection{Cross-Domain Region Ablation}

\begin{table*}[htp]
\centering
\small
\begin{tabular}{@{}llcccccccc@{}}
\toprule
\multirow{2}{*}{Method} & \multirow{2}{*}{Backbone} & \multicolumn{2}{c}{Bottle (Sim)} & \multicolumn{2}{c}{Hammer (Sim)} & \multicolumn{4}{c}{Real-World Tasks} \\
\cmidrule(lr){3-4} \cmidrule(lr){5-6} \cmidrule(lr){7-10}
& & Easy & Hard & Easy & Hard & Hammer & Pick Coke & Stack & Place Block \\
\midrule
RDT-1B (pretrained) & DiT-style & 79.8\% & 70.6\% & 75.6\% & 37.4\% & 12/20 & 13/20 & 6/20 & 15/20 \\
RDT-1B (scratch) & DiT-style & 56.0\% & 13.8\% & 51.6\% & 1.8\% & 6/20 & 7/20 & 0/20 & 7/20 \\
\midrule
\multicolumn{10}{l}{\textit{Grafted Initialization}} \\
RegGraft (SiT-XL) & DiT & 62.4\% & 14.6\% & 53.4\% & 4.2\% & 7/20 & 7/20 & 0/20 & 8/20 \\
\textbf{RegGraft} (RDT-1B) & DiT & 72.6\% & 27.4\% & 59.2\% & 11.6\% & 8/20 & 10/20 & 2/20 & 12/20 \\
\bottomrule
\end{tabular}
\caption{\textbf{Robot action generation results.} Success rates are evaluated over 100 trials per task per seed in simulation and 20 trials per task in the real world. Reported success rates for simulation tasks are averaged over five independent random seeds.}
\label{tab:action_results}
\end{table*}

For each donor, partial-reuse variants transfer $K$ blocks into the same target positions; only the donor region changes. The coordinate-overlap rule, gate, optimizer, data, budget, and seeds are fixed. All-mappable reuse uses a larger budget and is reported separately. Unlike SiT, the CKA proposals differ from equal-length geometric windows: RDT-1B uses 10--23 versus 8--21, and AudioX 5--15 versus 7--17. Table~\ref{tab:window_scan} shows that both CKA windows rank first and improve mean FID over geometric windows by 0.62 and 0.43, with paired 95\% intervals excluding zero. All-mappable reuse performs worse, so a larger budget is insufficient by itself. These results support donor-specific CKA over a fixed geometric rule for these pairs, not universal boundary optimality.

\subsubsection{Gate and Random-Weight Controls}

Because shape mismatch also changes copied blocks' adaLN gates, we separate donor reuse from gate activation. Gate-only changes target gates without donor tensors. Donor graft with native gates copies donor tensors but restores native gate values. Random-weight graft uses the same blocks, masks, parameter counts, and gates as RegGraft, replacing pretrained slices with matched random tensors.

Table~\ref{tab:gate_controls} shows that gate activation improves the native target, while donor-plus-gate gives the lowest FID for both donors. Pretrained slices help RDT-1B more than AudioX, and random-weight grafts do not consistently match them. Gates contribute but do not fully explain the RDT-1B gain.

\begin{table}[htp]
\centering
\small
\begin{tabular}{@{}lcc@{}}
\toprule
Initialization & RDT-1B & AudioX \\
\midrule
Native target & 17.97 & 17.97 \\
Gate-only, $\gamma=0.1$ & 17.58 & 17.63 \\
Random-weight graft, $\gamma=0.1$ & 17.75 & 17.81 \\
Donor graft, native gate & 17.12 & 17.34 \\
\textbf{Donor graft, $\gamma=0.1$} & \textbf{16.29} & \textbf{17.02} \\
\bottomrule
\end{tabular}
\caption{
\textbf{Controls for cross-domain Heterogeneous reuse.}
FID is reported after 80 target epochs. All rows use the same CKA-selected target blocks and target-stage budget. Random tensors match the copied parameter mask and initialization scale. Across five runs, standard deviations are below 0.5 for non-random configurations; the random-weight standard deviations are 1.08 for RDT-1B and 1.22 for AudioX.
}
\label{tab:gate_controls}
\end{table}

\subsection{Evaluation in Other Target Domains}

\subsubsection{Robot Action Generation}

\begin{figure*}[htp]
    \centering
    \begin{subfigure}[b]{0.164\textwidth}
        \centering
        \includegraphics[width=\textwidth]{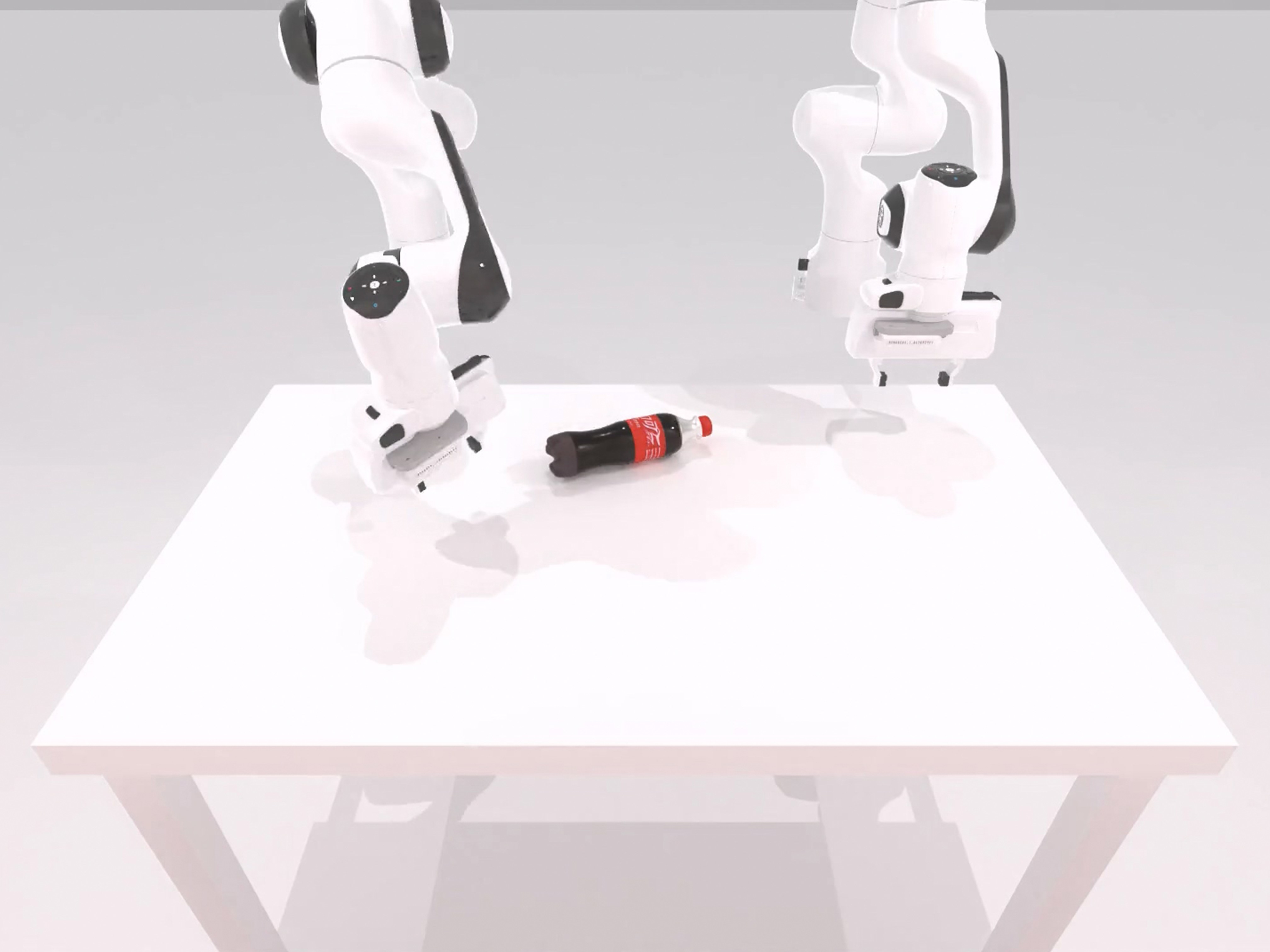}
        \caption{Bottle (Easy)}
    \end{subfigure}\hfill
    \begin{subfigure}[b]{0.164\textwidth}
        \centering
        \includegraphics[width=\textwidth]{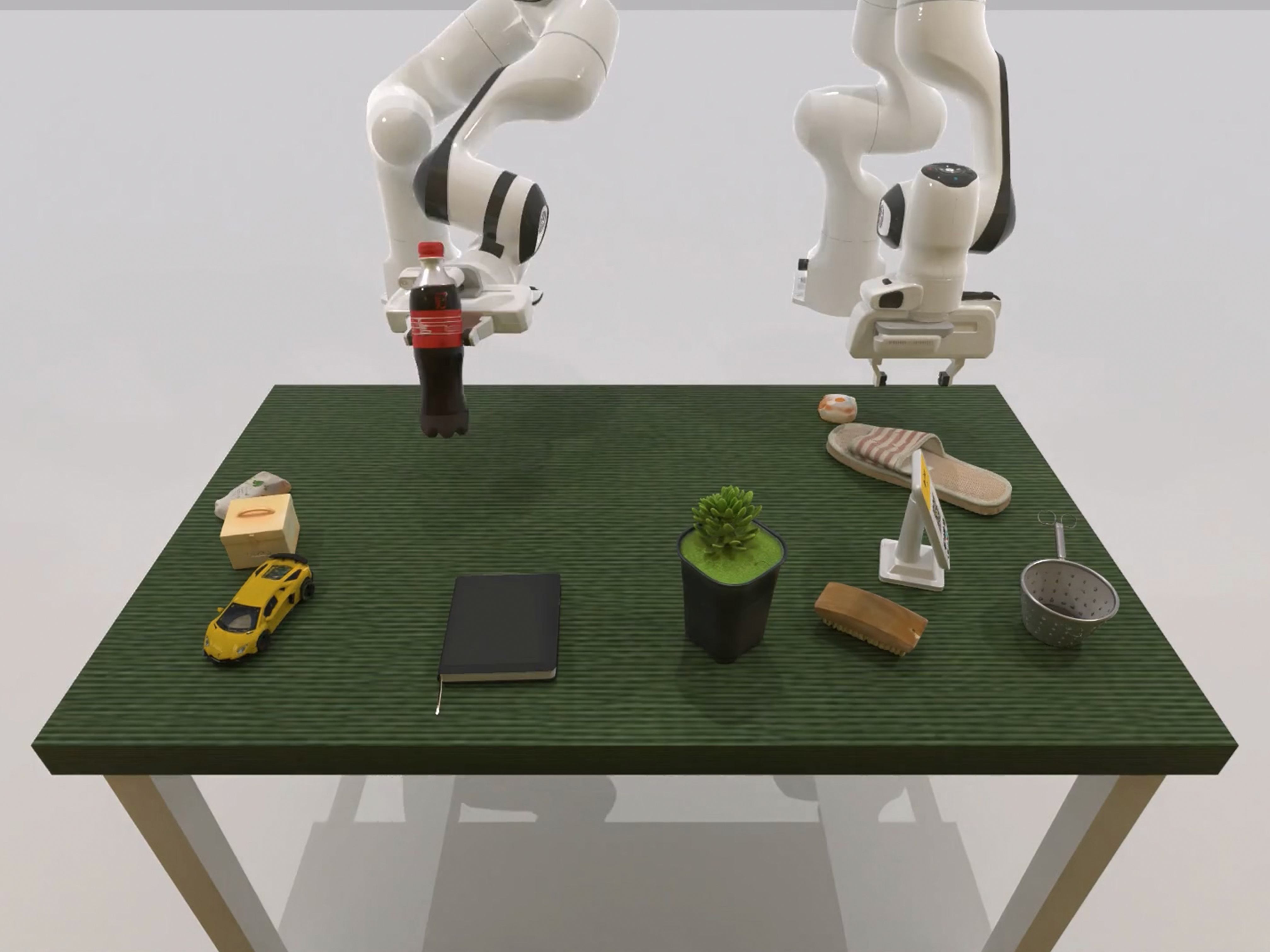}
        \caption{Bottle (Hard)}
    \end{subfigure}\hfill
    \begin{subfigure}[b]{0.164\textwidth}
        \centering
        \includegraphics[width=\textwidth]{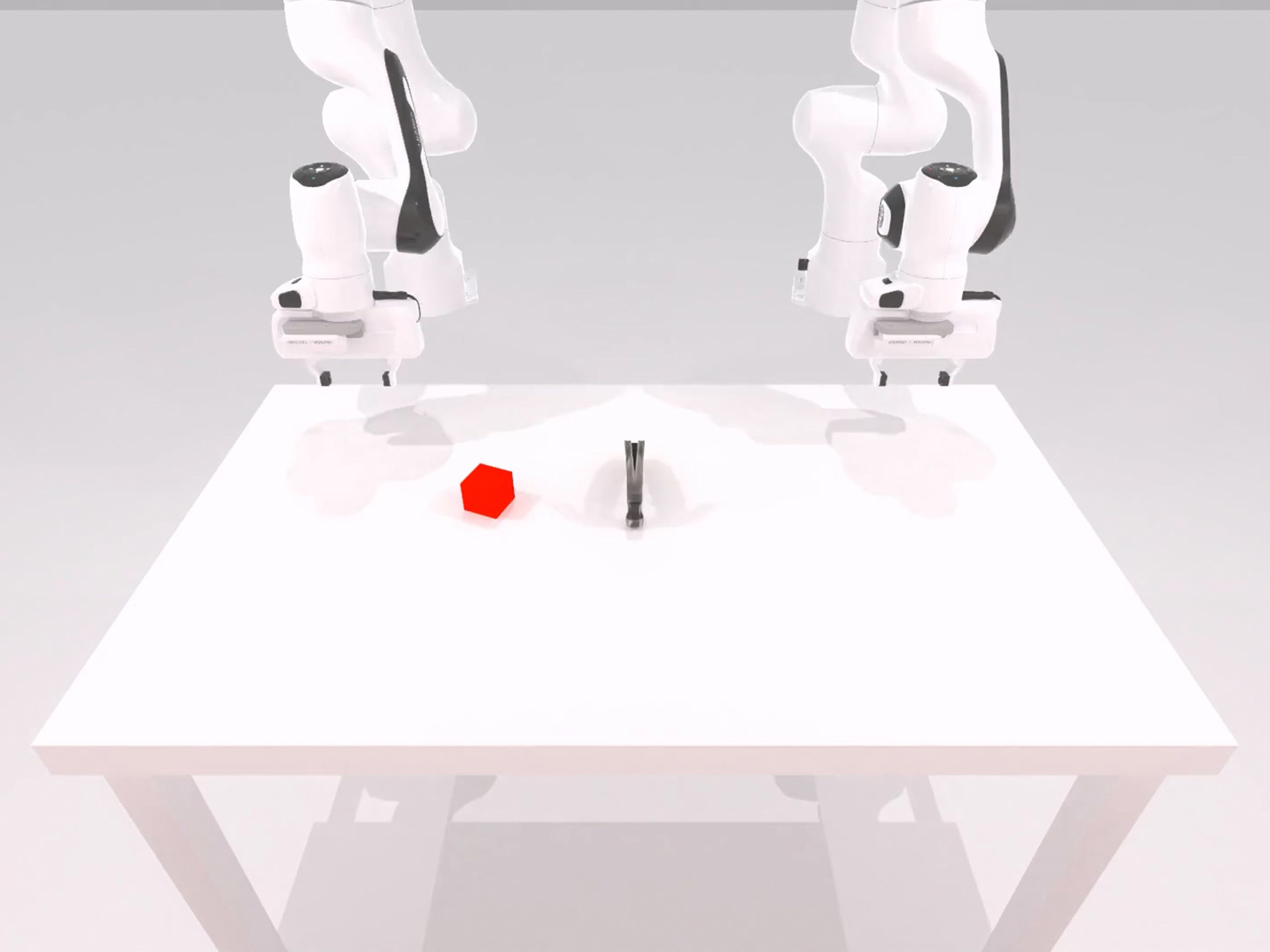}
        \caption{Hammer (Easy)}
    \end{subfigure}\hfill
    \begin{subfigure}[b]{0.164\textwidth}
        \centering
        \includegraphics[width=\textwidth]{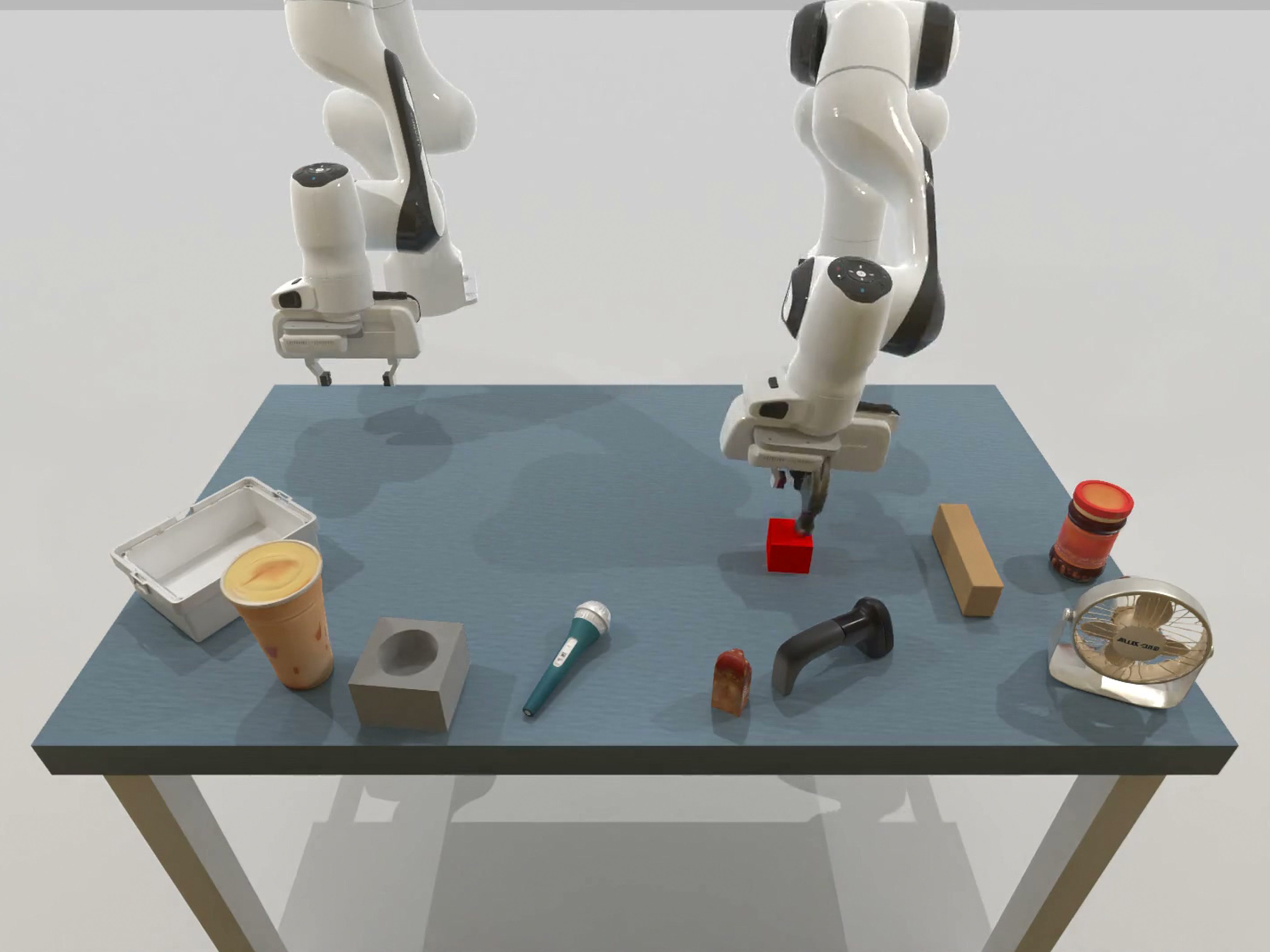}
        \caption{Hammer (Hard)}
    \end{subfigure}\hfill
    \begin{subfigure}[b]{0.164\textwidth}
        \centering
        \includegraphics[width=\textwidth]{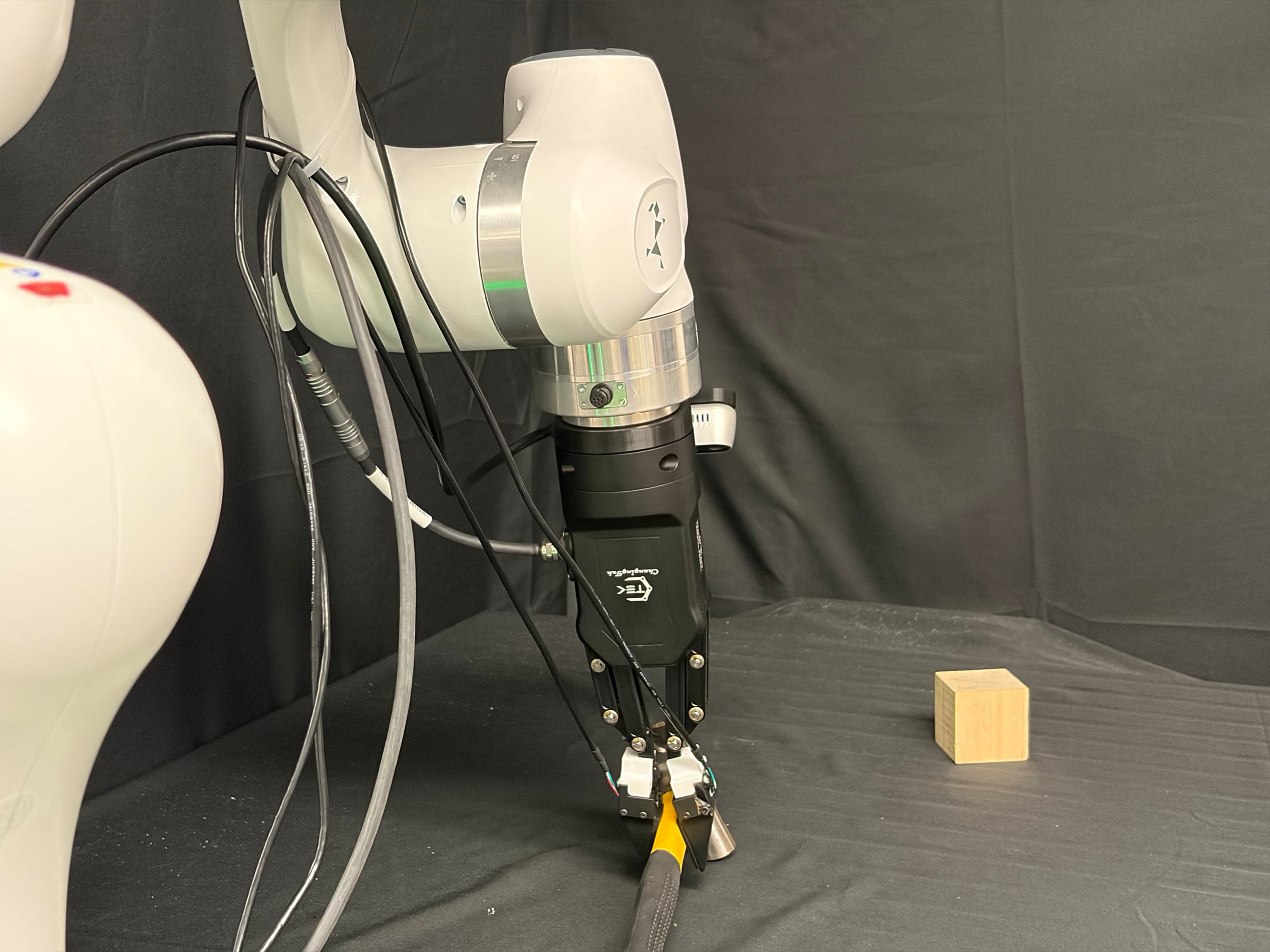}
        \caption{Hammer (Reach)}
    \end{subfigure}\hfill
    \begin{subfigure}[b]{0.164\textwidth}
        \centering
        \includegraphics[width=\textwidth]{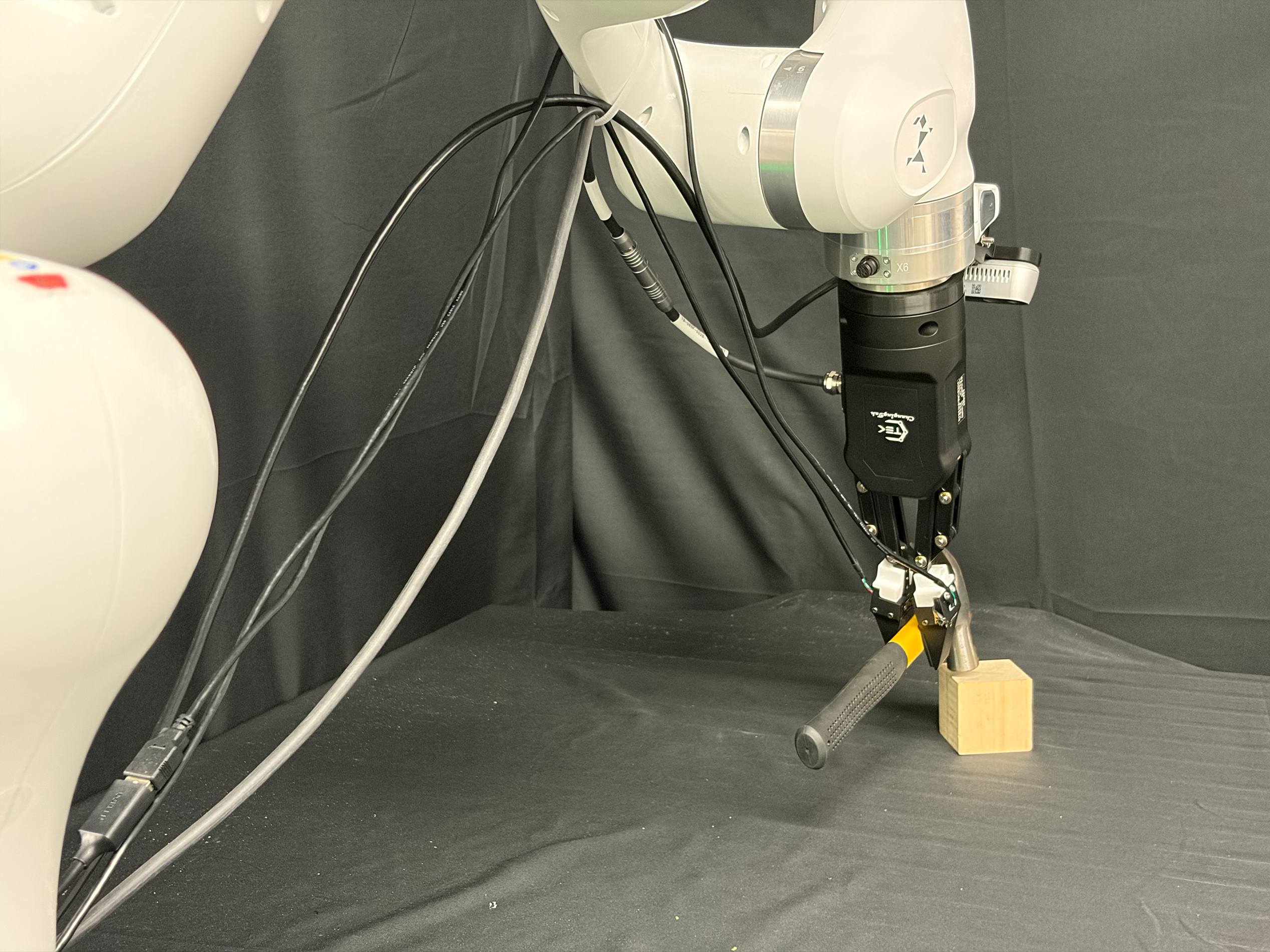}
        \caption{Hammer (Strike)}
    \end{subfigure}

    \begin{subfigure}[b]{0.164\textwidth}
        \centering
        \includegraphics[width=\textwidth]{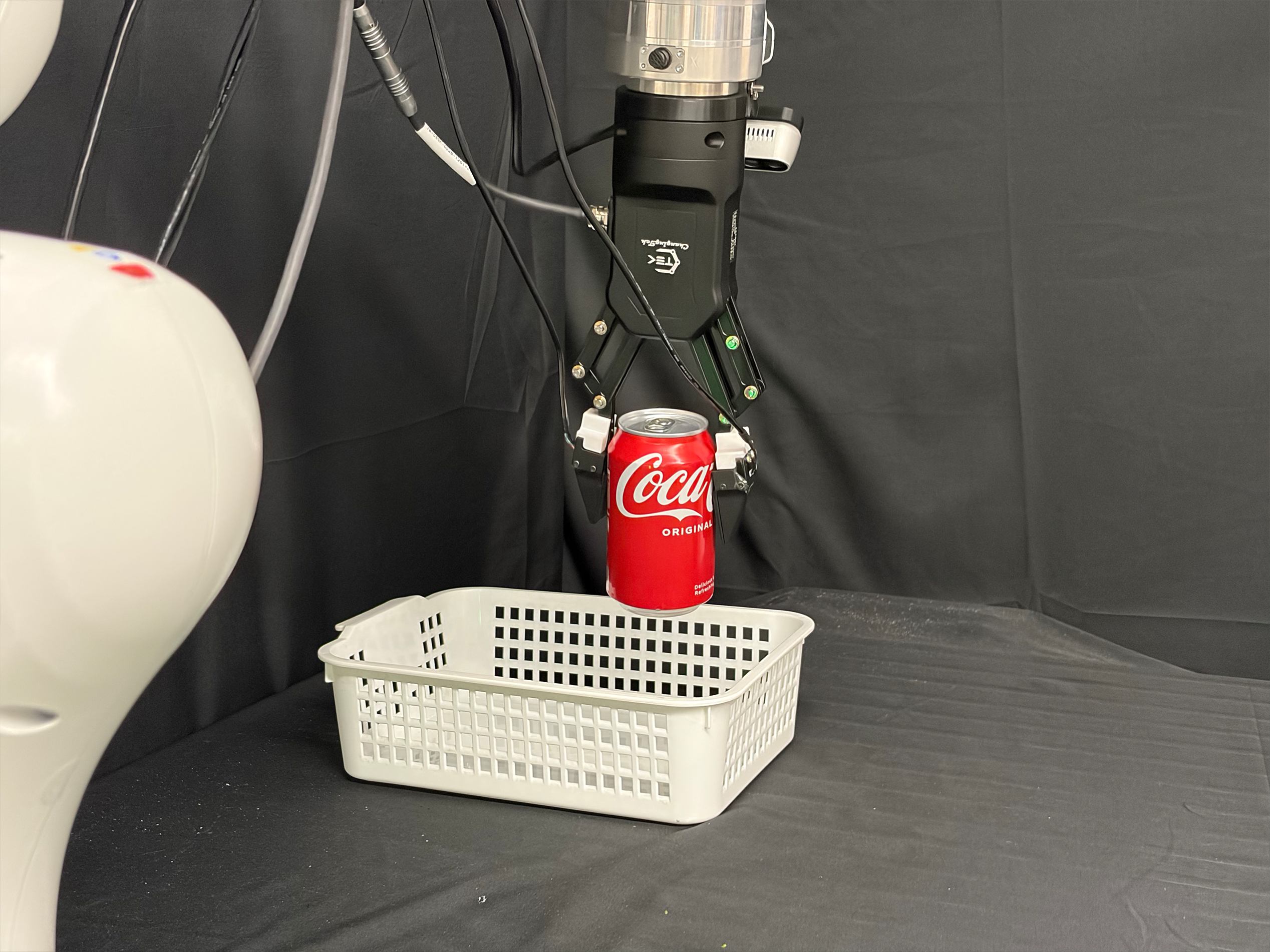}
        \caption{Coke (Pick)}
    \end{subfigure}\hfill
    \begin{subfigure}[b]{0.164\textwidth}
        \centering
        \includegraphics[width=\textwidth]{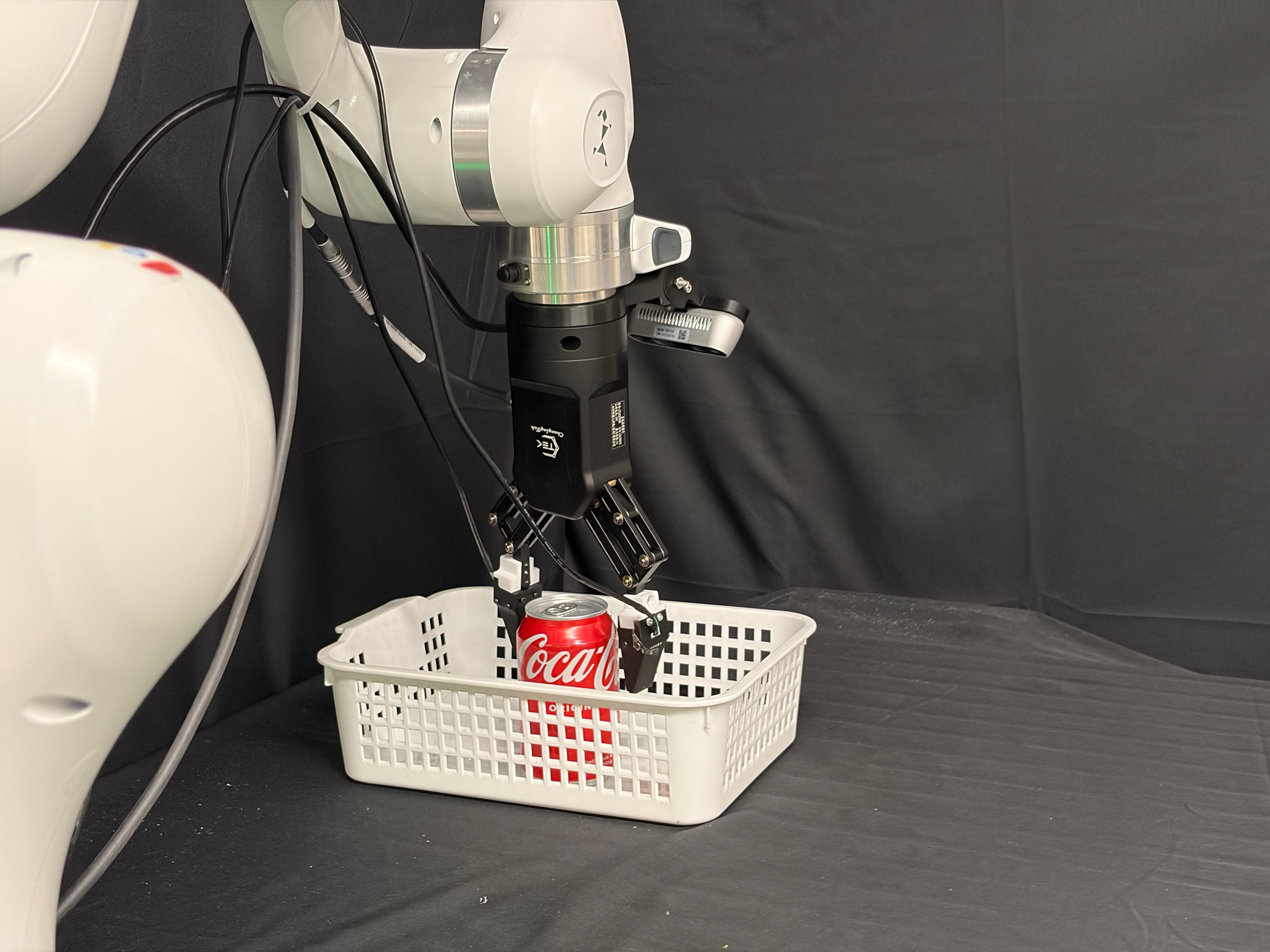}
        \caption{Coke (Place)}
    \end{subfigure}\hfill
    \begin{subfigure}[b]{0.164\textwidth}
        \centering
        \includegraphics[width=\textwidth]{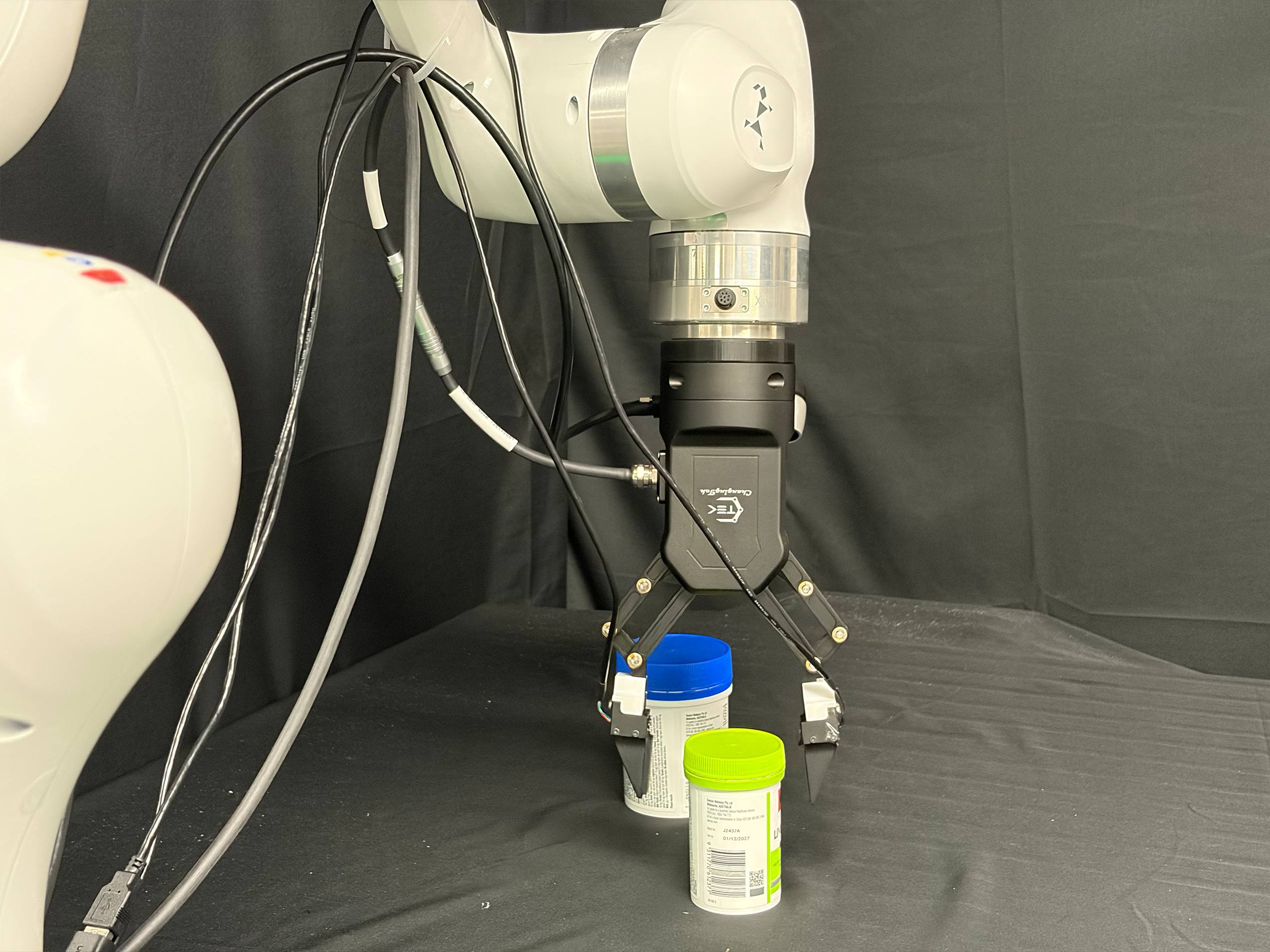}
        \caption{Stack (Pick)}
    \end{subfigure}\hfill
    \begin{subfigure}[b]{0.164\textwidth}
        \centering
        \includegraphics[width=\textwidth]{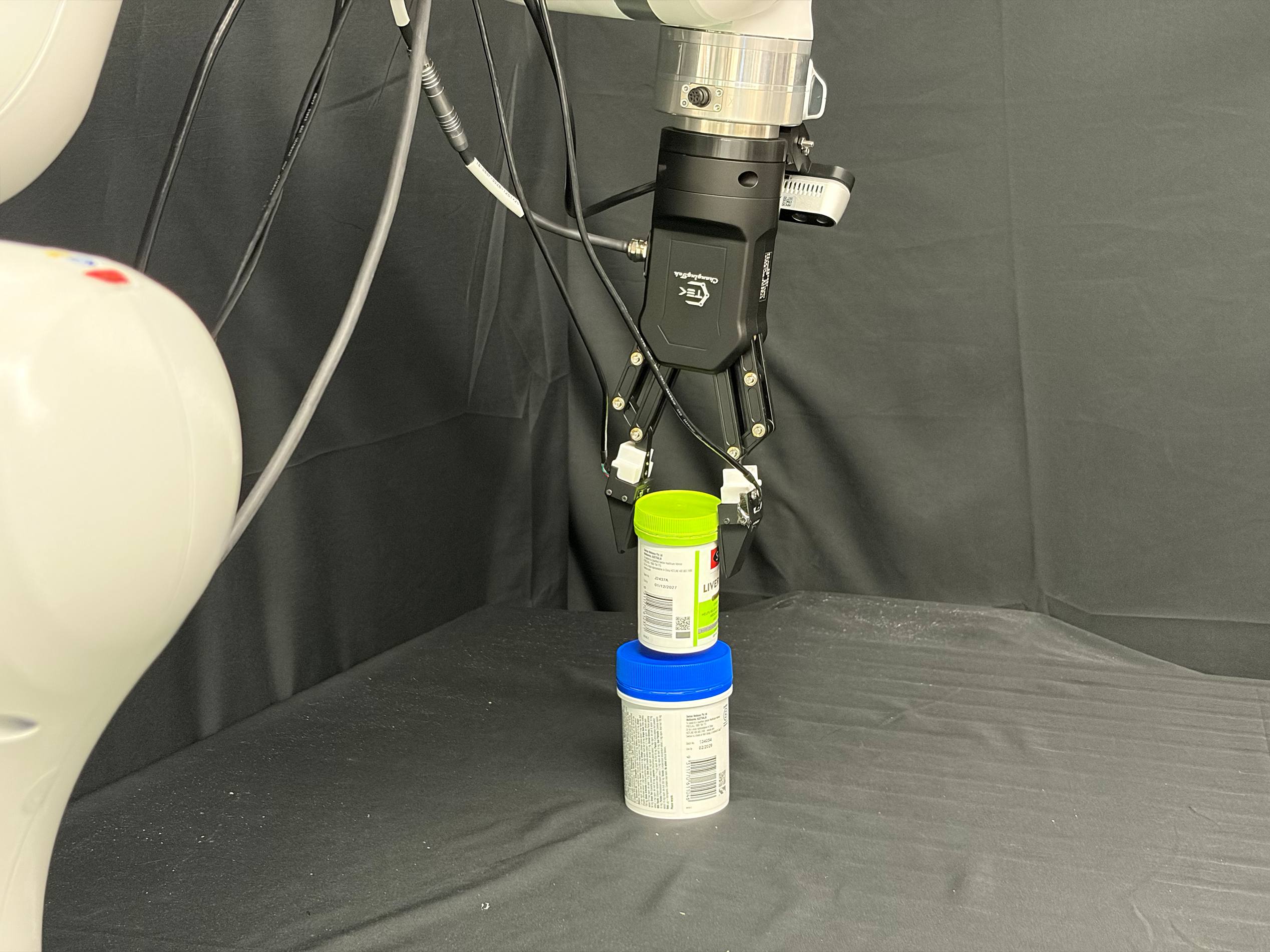}
        \caption{Stack (Place)}
    \end{subfigure}\hfill
    \begin{subfigure}[b]{0.164\textwidth}
        \centering
        \includegraphics[width=\textwidth]{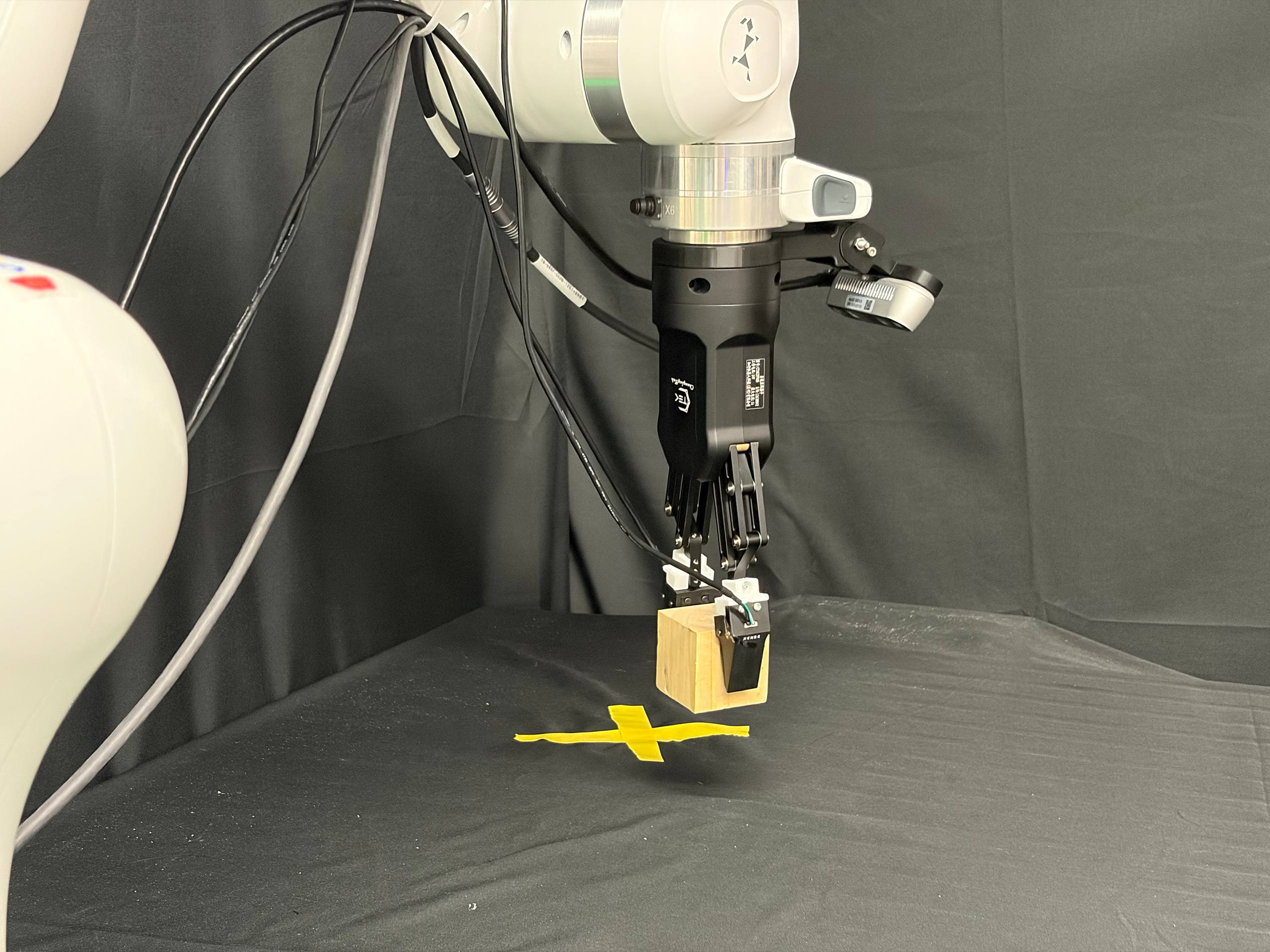}
        \caption{Block (Pick)}
    \end{subfigure}\hfill
    \begin{subfigure}[b]{0.164\textwidth}
        \centering
        \includegraphics[width=\textwidth]{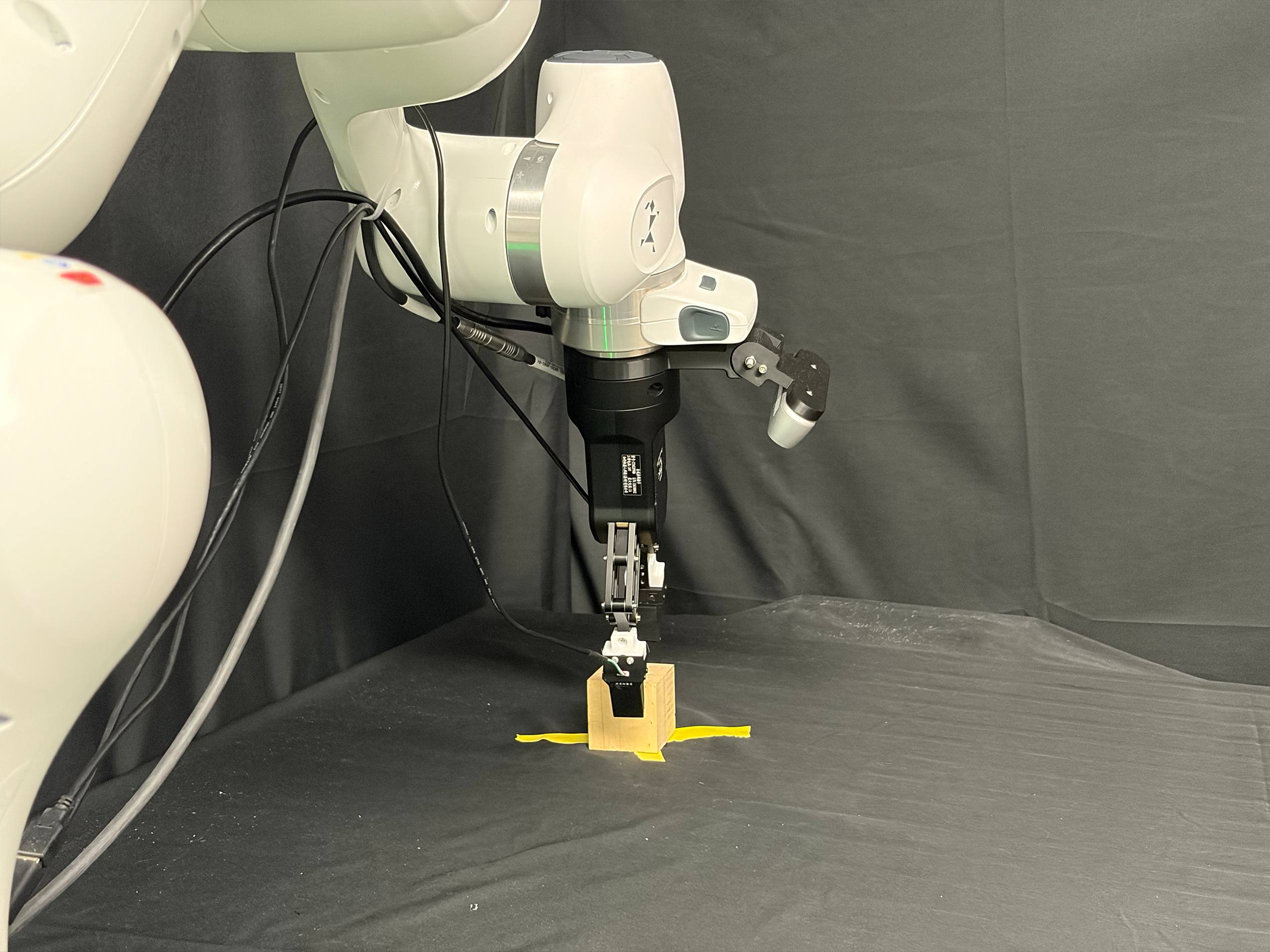}
        \caption{Block (Place)}
    \end{subfigure}
    \caption{\textbf{Embodied manipulation evaluation tasks.} Panels (a)--(d) show RoboTwin 2.0 simulation~\cite{chen2026robotwin} settings; panels (e)--(l) show real-world execution with Franka arms. Quantitative success rates are reported in Table~\ref{tab:action_results}.}
    \label{fig:robot_tasks}
\end{figure*}

Figure~\ref{fig:robot_tasks} shows the evaluated tasks. We evaluate RegGraft in RoboTwin 2.0 and with dual Franka arms. Simulation covers ``Adjust Bottle'' and ``Beat Block Hammer'' under \texttt{demo\_clean} and \texttt{demo\_randomized}; real-world tasks cover hammering, placing a Coke can, stacking bottles, and placing a block. Simulation uses 50 demonstrations per task and each real-world task 100 teleoperated demonstrations.

The target uses the RDT-1B block architecture with scratch initialization and shares its frozen vision--language encoder across variants. The in-domain RDT-1B donor uses Shape-Compatible Reuse; the cross-domain SiT donor uses Heterogeneous Reuse. The pretrained RDT-1B model is an upper bound, not an equal-initialization baseline. Table~\ref{tab:action_results} favors the in-domain RDT-1B region; cross-domain SiT gains are smaller and inconsistent across real-world tasks. With 20 trials per task, these counts are descriptive.

\subsubsection{Audio Generation}

\begin{table}[hp]
\centering
\small
\begin{tabular}{llc}
\toprule
Method & Backbone & FAD$\downarrow$ \\
\midrule
AudioX (pretrained) & DiT-style & 1.59 \\
AudioX (scratch) & DiT-style & 4.92 \\
\midrule
RegGraft (SiT-XL) & DiT & 4.53 \\
\textbf{RegGraft (AudioX)} & DiT & \textbf{3.28} \\
\bottomrule
\end{tabular}
\caption{
\textbf{Audio generation on AudioCaps.}
Target models are evaluated after 50K training iterations over five independent runs, with standard deviations below 0.5. The AudioX pretrained model is an upper bound rather than an equal-initialization baseline; the scratch target uses the same block architecture with independently initialized parameters.
}
\label{tab:audio_results}
\end{table}

We evaluate audio generation on AudioCaps~\cite{audiocaps}. The target uses the AudioX architecture with scratch initialization; its encoder and tokenizer remain task-specific. The in-domain AudioX donor uses Shape-Compatible Reuse and the cross-domain SiT donor Heterogeneous Reuse. The pretrained AudioX model is an upper bound. We use Fr\'echet Audio Distance (FAD)~\cite{kilgour2019frechet}, where lower is better. Table~\ref{tab:audio_results} favors the in-domain AudioX donor, while cross-domain SiT gives a smaller gain. This single benchmark and metric do not establish modality-independent transfer.

\subsection{Compatibility with Representation Alignment}

RegGraft changes initialization, whereas LayerSync modifies the target objective. Their combination tests complementarity between block reuse and training-time alignment.

\begin{table}[hp]
\centering
\small
\begin{tabular}{@{}lcc@{}}
\toprule
Method & FID@80 & FID@200 \\
\midrule
LayerSync & 11.24 & 8.28 \\
\textbf{LayerSync + RegGraft} & \textbf{10.17} & \textbf{8.01} \\
\bottomrule
\end{tabular}
\caption{
\textbf{Compatibility with representation alignment.}
RegGraft initializes the SiT CKA middle region before LayerSync training.
}
\label{tab:synergy}
\end{table}

The combination improves mean FID by 1.07 at 80 epochs and 0.27 at 200. This is consistent with the methods acting at different optimization stages, but the smaller long-budget difference requires per-seed uncertainty.

\section{Limitations and Future Work}

For SiT-XL/2, the CKA-selected window coincides with the geometric middle, so the in-domain experiment cannot isolate the contribution of CKA from that of block position. The cross-domain scans distinguish these choices but cover only two donor--target pairs and five paired seeds. RegGraft currently relies on visual inspection to identify region boundaries, and future work will explore methods for automatically segmenting the full donor CKA matrix into contiguous regions. RegGraft also assumes comparable donor and target depths. Whether same-index placement remains effective when block counts differ substantially is an open question for Heterogeneous Reuse. For the RDT-1B and AudioX donors, gate-only initialization lowers FID by 0.39 and 0.34, respectively. At a fixed gate setting, selecting the CKA window over the geometric middle lowers FID by 0.62 and 0.43, respectively. On SiT-XL/2, RegGraft's FID improves only slightly from 8.25 at 200 epochs to 8.13 at 400 epochs, while LayerSync improves from 8.28 to 6.94 over the same interval. These results suggest that RegGraft is most useful for early target-stage optimization under a limited block-reuse budget. When a compatible full checkpoint is available and the reuse budget is unrestricted, full-checkpoint reuse remains preferable.

\section{Conclusion}

RegGraft reuses the donor's CKA middle region as a pretrained Transformer initialization unit. Under a fixed in-domain budget, it gives the best mean among tested SiT windows; Early+middle has lower FID but transfers more blocks and is not the default. Full-backbone reuse remains strongest when unconstrained. In equal-length cross-domain scans, CKA regions rank first among 15 RDT-1B and 14 AudioX windows, improving FID over geometric alternatives by 0.62 and 0.43 with paired 95\% intervals excluding zero. These results support CKA-middle reuse in the tested pairs, while broader donor coverage, larger-seed studies, and transfers across substantial depth disparities remain open.

\section*{Acknowledgments}
This work was supported by the National Natural Science Foundation of China Regional Innovation and Development Joint Fund (U24A20277), in part by the Beijing Natural Science Foundation International Scientists Project IS26042, in part by the State Key Laboratory of High-end Heavy-load Robots (Open Fund Project No. HHR2026010110) and in part by the Beijing Natural Science Foundation (Grant No. L2610059). The authors thank Yichen Luo and Yuanhao Liu for their support during the paper writing and robot experiments. They also gratefully acknowledge the reviewers, the Senior Program Committee, and the Area Chair for their constructive comments and support. Finally, the authors extend their thanks to Nemo (the author's cat), who served as the prototype for the digital character.

\bibliography{aaai2027}

\appendix

\section{CKA Evolution during Donor Training}
\begin{figure*}[htp]
    \centering
    \IfFileExists{figs/200k.pdf}{\includegraphics[width=0.235\textwidth]{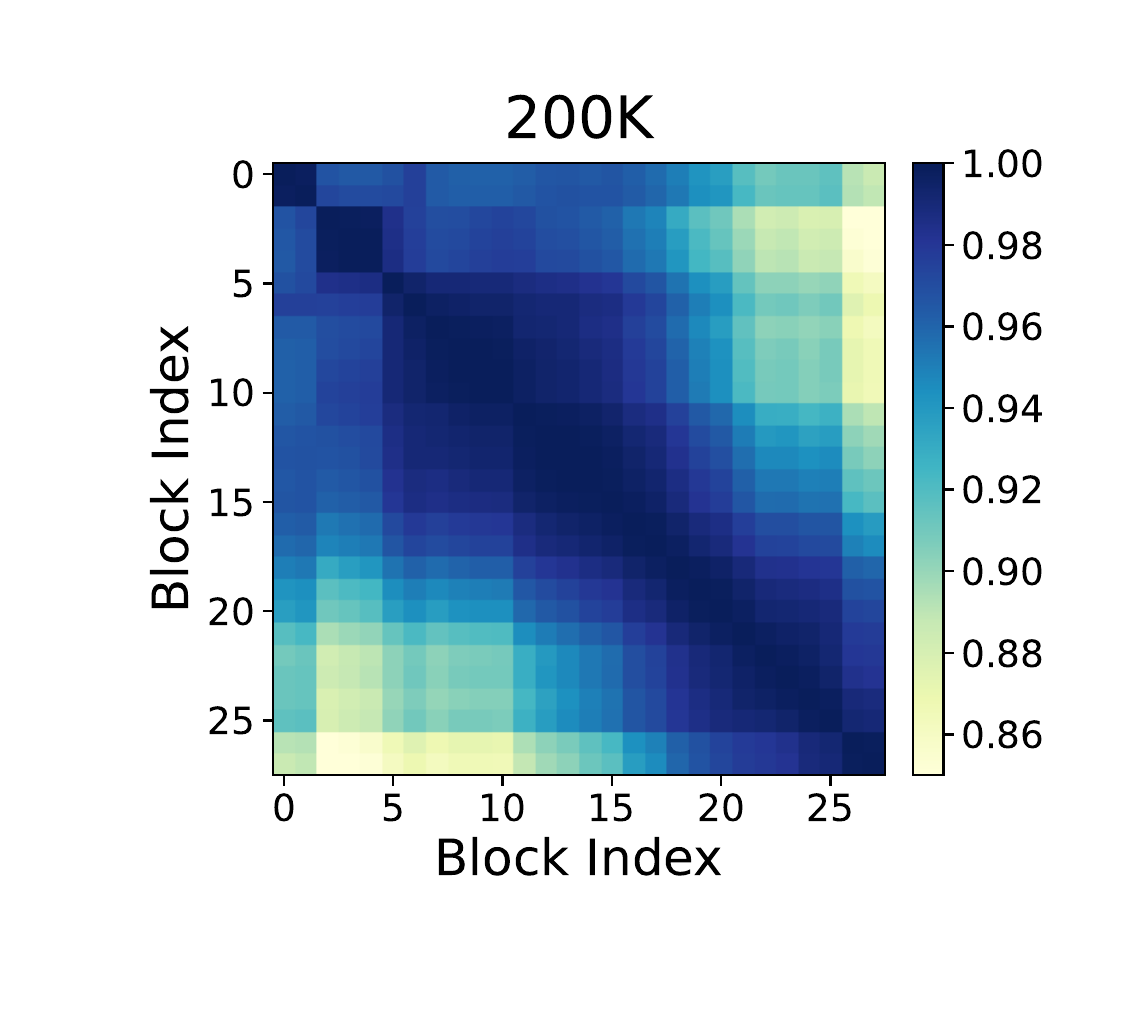}}{\fbox{\parbox[c][0.13\textheight][c]{0.215\textwidth}{\centering 200K\\\texttt{figs/200k.pdf}}}}\hfill
    \IfFileExists{figs/400k.pdf}{\includegraphics[width=0.235\textwidth]{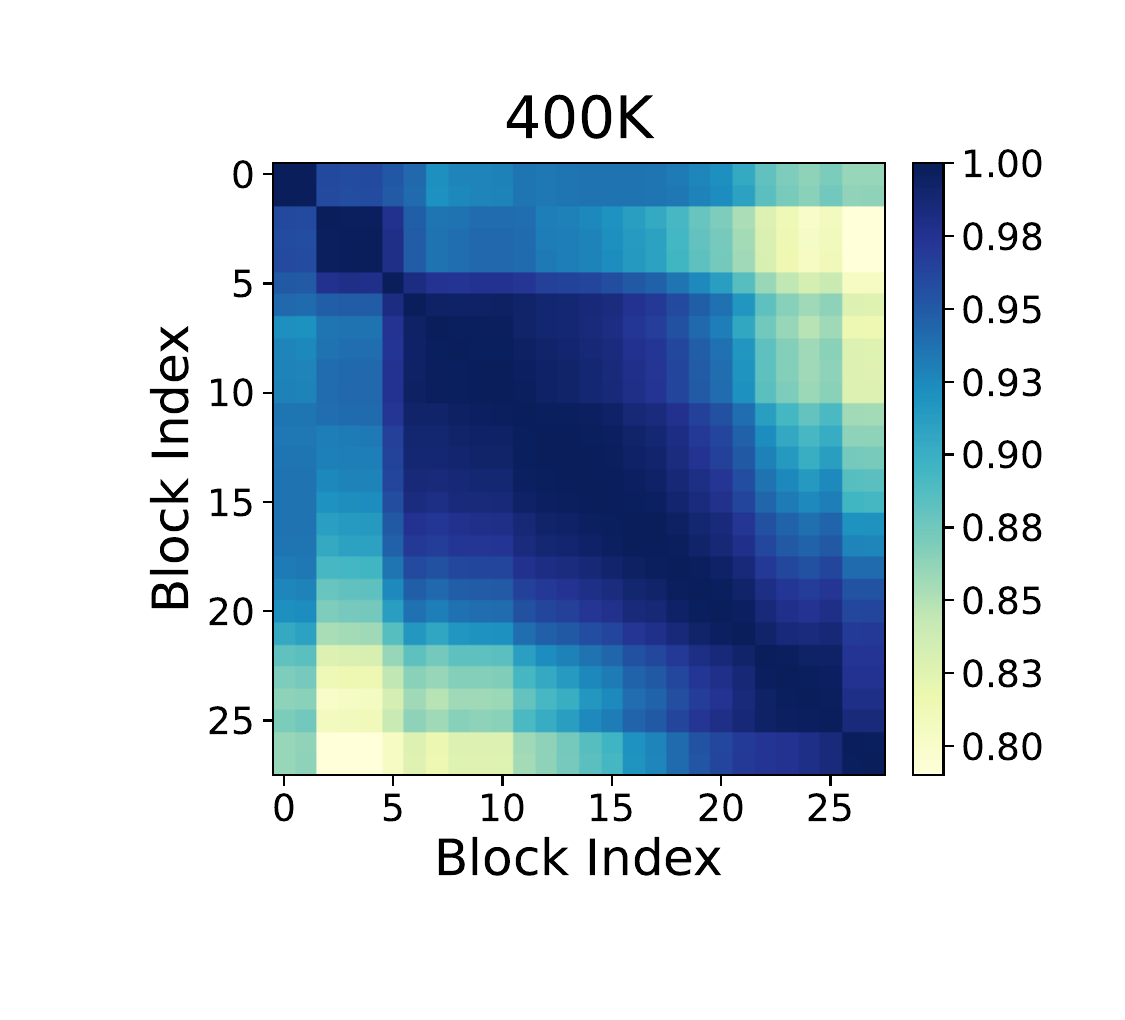}}{\fbox{\parbox[c][0.13\textheight][c]{0.215\textwidth}{\centering 400K\\\texttt{figs/400k.pdf}}}}\hfill
    \IfFileExists{figs/800k.pdf}{\includegraphics[width=0.235\textwidth]{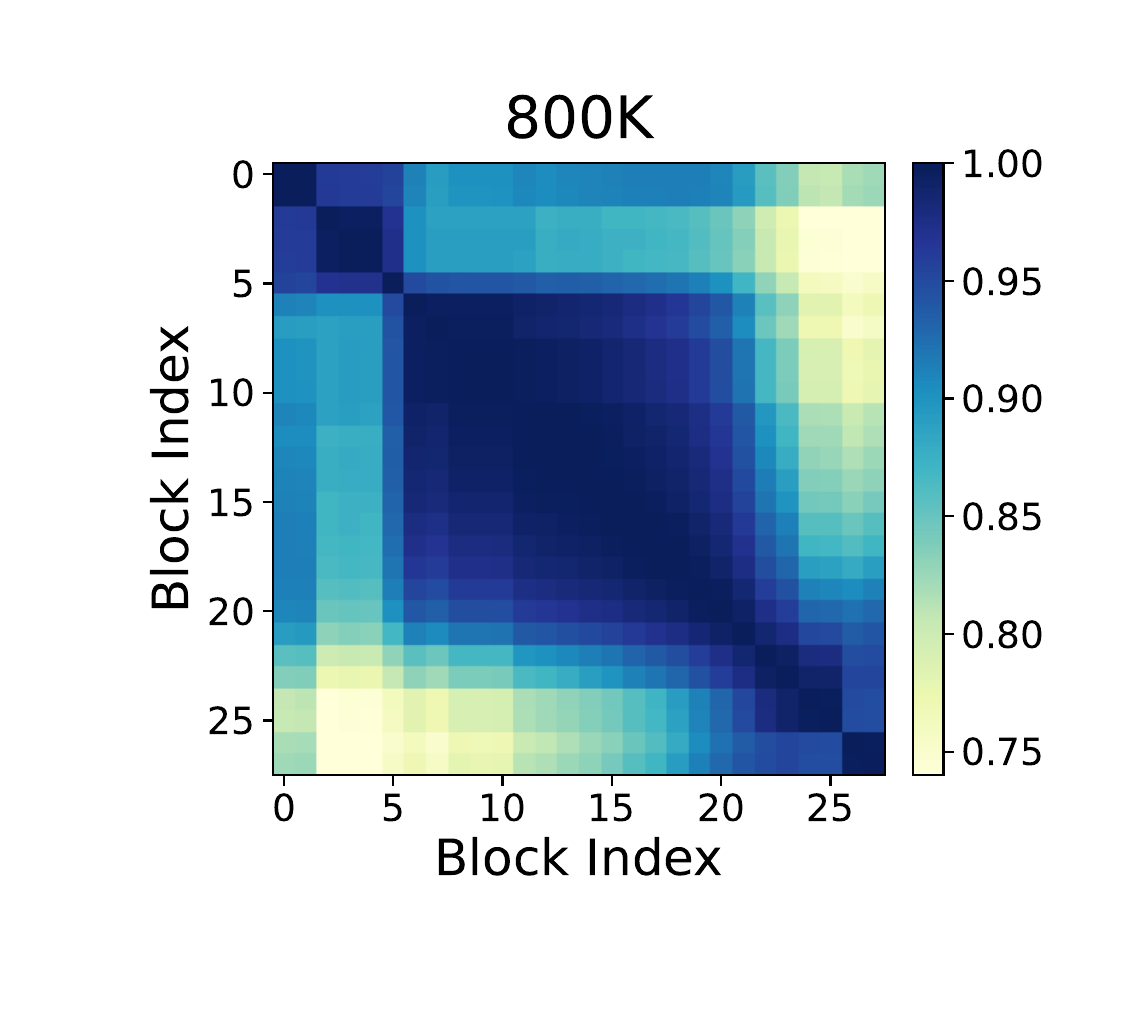}}{\fbox{\parbox[c][0.13\textheight][c]{0.215\textwidth}{\centering 800K\\\texttt{figs/800k.pdf}}}}\hfill
    \IfFileExists{figs/2m.pdf}{\includegraphics[width=0.235\textwidth]{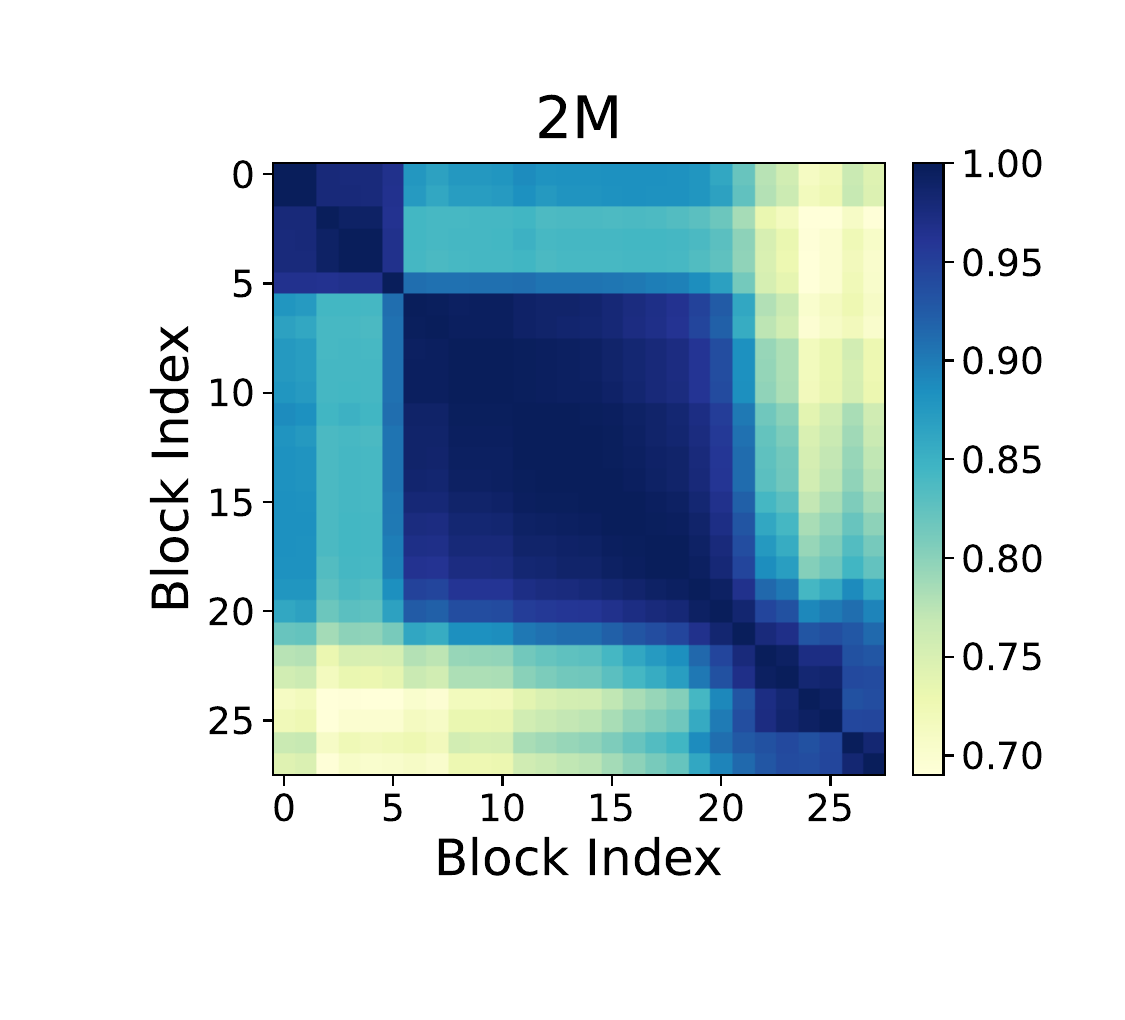}}{\fbox{\parbox[c][0.13\textheight][c]{0.215\textwidth}{\centering 2M\\\texttt{figs/2m.pdf}}}}
    \caption{\textbf{Progressive emergence of block groups during donor convergence.} The checkpoint CKA matrices progress from relatively homogeneous block similarities toward three depth-dependent groups. The distinct middle group becomes clearer over training and motivates middle-region reuse.}
    \label{supp:fig:cka-evolution}
\end{figure*}

The checkpoint analysis tracks donor CKA structure at 200K, 400K, 800K, and 2M training steps. Block representations evolve from a comparatively homogeneous pattern toward three depth-dependent groups, with the middle group becoming clearer as training progresses (Figure~\ref{supp:fig:cka-evolution}). Figure~\ref{fig:pri} experiment setting includes the 400-epoch SiT donor used for the ImageNet result. The robot-action headline is the unweighted mean over four simulation and four real-world task success rates.

\paragraph{Boundary stability.}
We estimate donor CKA before target training using 128 native-domain inputs and up to 512 token observations per block. Across five independent batches, both endpoints matched the reference in four of five estimates for each donor. The modal windows were 7--22 for SiT-XL/2, 10--23 for RDT-1B, and 5--15 for AudioX. For SiT, exact agreement was 3/5 at 64 inputs and 5/5 at both 256 and 512 inputs. With the input count fixed at 128, agreement was 3/5 at 256 token observations and 5/5 at 1,024. Resampling timesteps and noise gave 4/5. The modal region was unchanged across these settings.

\section{Source Windows and Target Placement}

\paragraph{Fixed-length source windows.}
Table~\ref{supp:tab:window-scans} records the complete in-domain and cross-domain scans. Each row changes only the contiguous donor window. Target positions, mapping rule, training budget, and evaluation protocol are fixed within a donor. The CKA and geometric windows coincide for SiT-XL/2. For RDT-1B and AudioX, the respective geometric windows start at blocks 8 and 7, while the CKA windows start at blocks 10 and 5. The paired comparisons appear in Tables~\ref{tab:sit_window_summary} and~\ref{tab:window_scan}.

\paragraph{Target placement.}
We next fix the CKA source window and vary its placement in the target. Placing SiT blocks 7--22 at target blocks 4--19, 7--22, or 10--25 yields FIDs of 11.42, 10.47, and 11.68, respectively. For RDT-1B blocks 10--23, same-index placement gives 16.29 versus 16.88 for the best tested shifted placement (6--19). For AudioX blocks 5--15, the corresponding FIDs are 17.02 at 5--15 and 17.28 at 3--13. Same-index placement gives the lowest observed FID for all three donors within the tested placements.

\paragraph{Unequal reuse budgets.}
At 40 target epochs, SiT-XL/2 reaches FID 28.86 from scratch, 19.48 when copying blocks 7--22, and 13.04 when copying blocks 1--22. The last comparison adds six pretrained blocks. At 50 epochs, extending the CKA middle back to block 1 also lowers FID for RDT-1B (19.01 to 18.23) and AudioX (20.08 to 19.44). These results measure the joint effect of source region and reuse budget.

\begin{table}[h]
\centering
\small
\setlength{\tabcolsep}{2pt}
\begin{tabular*}{\columnwidth}{@{\extracolsep{\fill}}rrrr@{}}
\toprule
Start & SiT-XL/2 & RDT-1B & AudioX \\
      & $K=16$   & $K=14$ & $K=11$ \\
\midrule
1 & $14.42\pm0.07$ & $17.62\pm0.14$ & $17.75\pm0.13$ \\
2 & $14.10\pm0.07$ & $17.50\pm0.12$ & $17.68\pm0.12$ \\
3 & $13.65\pm0.08$ & $17.38\pm0.11$ & $17.60\pm0.11$ \\
4 & $13.20\pm0.07$ & $17.26\pm0.10$ & $17.52\pm0.09$ \\
5 & $12.48\pm0.09$ & $17.15\pm0.10$ & $\mathbf{17.02\pm0.09}$ \\
6 & $11.69\pm0.06$ & $17.05\pm0.10$ & $17.20\pm0.10$ \\
7 & $\mathbf{10.47\pm0.05}$ & $16.95\pm0.10$ & $17.45\pm0.12$ \\
8 & $11.32\pm0.07$ & $16.91\pm0.10$ & $17.52\pm0.13$ \\
9 & $12.35\pm0.06$ & $16.60\pm0.09$ & $17.75\pm0.14$ \\
10 & $13.15\pm0.08$ & $\mathbf{16.29\pm0.08}$ & $17.90\pm0.16$ \\
11 & $13.80\pm0.07$ & $16.75\pm0.10$ & $18.05\pm0.16$ \\
12 & $14.55\pm0.06$ & $17.10\pm0.12$ & $18.25\pm0.16$ \\
13 & $15.20\pm0.07$ & $17.40\pm0.13$ & $18.45\pm0.17$ \\
14 & -- & $17.80\pm0.15$ & $18.60\pm0.18$ \\
15 & -- & $18.45\pm0.17$ & -- \\
\bottomrule
\end{tabular*}
\caption{FID on the SiT-XL/2 target at 80 epochs (mean $\pm$ sample SD over five paired seeds). A window starting at $s$ copies donor blocks $s$ through $s+K-1$. Bold marks the CKA window. Dashes denote windows beyond the donor depth.}
\label{supp:tab:window-scans}
\end{table}

\section{Heterogeneous Transfer Controls}

For every heterogeneous donor--target pair, the donor range, parameter-key mapping, copied mask, and adaLN gate value are fixed before target training. The target input interface, conditioning modules, and prediction head remain target-initialized. Coordinate-aligned overlaps are copied independently for $Q$, $K$, $V$, attention-output, and feed-forward tensors. Unmatched entries retain the target initialization.

\begin{table}[htbp]
\centering
\small
\setlength{\tabcolsep}{3pt}
\begin{tabular*}{\columnwidth}{@{\extracolsep{\fill}}rrrrrr@{}}
\toprule
Epochs & FID & sFID & IS & Prec. & Rec. \\
\midrule
100 & 2.25 & 4.56 & 210.9 & 0.80 & 0.61 \\
200 & 2.19 & 4.50 & 232.6 & 0.79 & 0.62 \\
400 & 2.13 & 4.54 & 257.2 & 0.81 & 0.62 \\
\bottomrule
\end{tabular*}
\caption{Guided ImageNet-1K generation with SiT-XL/2 donor blocks 7--22 and CFG scale 1.5. Epochs count target training after grafting.}
\label{supp:tab:diffusion-comparison}
\end{table}

Table~\ref{supp:tab:mapping-controls} tests sensitivity to the ordering of the copied values. With the gate fixed at $\gamma=0.1$, permuting hidden channels raises mean FID by 1.19 for RDT-1B and 0.53 for AudioX. Permuting attention heads also raises FID for both donors. All permutations preserve the copied values and parameter count. Table~\ref{tab:gate_controls} reports the gate-only and random-weight baselines.

\begin{table}[htbp]
\centering
\small
\setlength{\tabcolsep}{2pt}
\begin{tabular*}{\columnwidth}{@{\extracolsep{\fill}}lrr@{}}
\toprule
Copied weights & RDT-1B & AudioX \\
\midrule
Original order & $\mathbf{16.29 \pm 0.08}$ & $\mathbf{17.02 \pm 0.09}$ \\
Permute channels & $17.48 \pm 0.10$ & $17.55 \pm 0.11$ \\
Permute $Q/K/V$ heads & $17.25 \pm 0.11$ & $17.42 \pm 0.12$ \\
Within-tensor shuffle & $17.70 \pm 0.15$ & $17.75 \pm 0.16$ \\
\bottomrule
\end{tabular*}
\caption{Effect of donor coordinate order on SiT-XL/2 FID (mean $\pm$ sample SD over five paired seeds at 80 target epochs). The CKA window and copied mask are fixed within each donor.}
\label{supp:tab:mapping-controls}
\end{table}

The gate sweep shows a limit of this transfer rule. At $\gamma=1.0$, the RDT-1B and AudioX grafts give FIDs of 18.82 and 18.95, respectively, compared with 18.45 and 18.52 for gate-only initialization at the same gate setting.

\section{Reproducibility Details}

\paragraph{Image generation.}
The image targets use the SiT family with a patch size of 2 in latent space. SiT-B/2 has 12 Transformer blocks, hidden width 768, 12 attention heads, and approximately 130M parameters. SiT-L/2 has 24 blocks, hidden width 1,024, 16 heads, and approximately 458M parameters. SiT-XL/2 has 28 blocks, hidden width 1,152, 16 heads, and approximately 675M parameters. All image experiments use a global batch size of 256. Target models are optimized with AdamW using a learning rate of $1\times10^{-4}$, $\beta_1=0.9$, $\beta_2=0.999$, and no weight decay. An exponential moving average with decay 0.9999 is maintained for evaluation. Epoch counts in the paper refer only to target-stage training and exclude donor pretraining. All image targets use the same ImageNet-1K split and preprocessing pipeline. A frozen image autoencoder maps each center-cropped $256\times256$ image to a $32\times32\times4$ latent. Evaluation uses 50K generated samples and a 250-step ODE solver. The main target-stage FID comparison uses no classifier-free guidance (CFG). Table~\ref{supp:tab:diffusion-comparison} reports the separate guided evaluation.

\paragraph{Audio and robot evaluation.}
The audio-generation experiments use the public AudioCaps dataset and its official training, validation, and test partitions. Each example consists of an approximately 10-second audio clip paired with a natural-language caption. Audio is resampled and converted to the task-native latent representation used by AudioX. The audio encoder and text tokenizer are held fixed across the scratch and grafted targets, so the compared runs differ only in the initialization of the selected Transformer blocks. Models are trained for 50K target-stage iterations and evaluated with Fr\'echet Audio Distance over five independent runs. Table~\ref{tab:audio_results} reports the results.

The simulated robot-action data are generated with RoboTwin 2.0. We use the ``Adjust Bottle'' and ``Beat Block Hammer'' tasks under both \texttt{demo\_clean} and \texttt{demo\_randomized}. The clean setting fixes the initial object and robot configurations, whereas the randomized setting perturbs object poses and scene configurations. Each simulation policy is trained from 50 demonstrations per task. Simulation success rates are averaged over five seeds, with 100 evaluation episodes per task and seed. The real-world set contains 100 teleoperated demonstrations for each of four dual-Franka manipulation tasks: hammering, placing a Coke can, stacking bottles, and placing a block. Real-world results use 20 evaluation trials per task. Demonstrations used for policy training and evaluation episodes are disjoint. The target policies share the same frozen RDT-1B vision--language encoder. Table~\ref{tab:action_results} gives the task-level results.

\paragraph{Compute and repeated runs.}
Image training uses distributed data parallelism across eight NVIDIA H200 GPUs with a global batch of 256. The software environment uses Ubuntu 22.04 LTS, Python 3.10, PyTorch 2.4, torchvision 0.19, CUDA 12.4, cuDNN 9, and NCCL 2.20. Training uses automatic mixed precision, with single precision for CKA and metric accumulation where needed. We seed Python, NumPy, PyTorch, and the data sampler and disable cuDNN benchmarking for repeated comparisons. Paired 95\% confidence intervals use a two-sided Student-$t$ interval on the five within-seed FID differences.

\end{document}